\documentclass[10pt,a4paper]{article}
\usepackage[T1]{fontenc}
\usepackage[a4paper,left=24mm,right=24mm,top=24mm,bottom=24mm,headheight=15pt]{geometry}
\usepackage[numbers,sort&compress]{natbib}
\usepackage{newtxtext,amsmath,amssymb,bm,graphicx,xcolor,booktabs,array,makecell,caption,enumitem,etoolbox}
\usepackage{longtable,tabularx,fvextra,needspace,algorithm,algpseudocode,setspace,placeins,xurl,microtype}
\usepackage[hidelinks,bookmarksnumbered,bookmarksopen=false]{hyperref}
\hypersetup{pdfauthor={Shiduo Wang, Lizheng Wang},pdftitle={Theory-Guided Encoding with Large Language Models for Fake Review Detection}}
\setlist{nosep}
\setlist[enumerate,1]{label=(\arabic*)}
\AtBeginDocument{\apptocmd{\thebibliography}{\interlinepenalty=10000}{}{}}
\makeatletter
\renewcommand{\section}{\@startsection{section}{1}{0pt}{-10pt}{5pt}{\normalfont\sffamily\large\bfseries\raggedright}}
\renewcommand{\subsection}{\@startsection{subsection}{2}{0pt}{-8pt}{4pt}{\normalfont\sffamily\fontsize{11}{13}\selectfont\bfseries\raggedright}}
\renewcommand{\subsubsection}{\@startsection{subsubsection}{3}{0pt}{-6pt}{4pt}{\normalfont\sffamily\normalsize\bfseries\itshape\raggedright}}
\makeatother
\definecolor{codeborder}{gray}{0.74}
\algrenewcommand{\algorithmicrequire}{\textbf{Input:}}
\algrenewcommand{\algorithmicensure}{\textbf{Output:}}
\DeclareUnicodeCharacter{2212}{\ensuremath{-}}
\DeclareUnicodeCharacter{2192}{\ensuremath{\rightarrow}}
\DeclareUnicodeCharacter{00D7}{\ensuremath{\times}}
\AtBeginEnvironment{table}{\small\singlespacing}
\AtBeginEnvironment{longtable}{\small\singlespacing}
\AtBeginEnvironment{thebibliography}{\small\singlespacing}
\fvset{formatcom=\ttfamily}
\begin{document}
\begin{center}
{\sffamily\bfseries\fontsize{18}{22}\selectfont Theory-Guided Encoding with Large Language Models\\for Fake Review Detection\par}
\vspace{7pt}
{\large Shiduo Wang\qquad Lizheng Wang\textsuperscript{*}\par}
\vspace{3pt}
{\small Faculty of Business for Science and Technology, School of Management,\\
University of Science and Technology of China, No. 96 Jinzhai Road, Baohe District, Hefei, Anhui 230026, China\par}
{\small \textsuperscript{*}Corresponding author: \href{mailto:lzwang@mail.ustc.edu.cn}{\nolinkurl{lzwang@mail.ustc.edu.cn}}\par}
\end{center}
\section*{Abstract}
Pretrained text encoders (e.g., BERT, RoBERTa) capture contextual information but often leave links to theoretically meaningful deception cues implicit. Large language models (LLMs) can make these links explicit, yet hallucinations and stochastic generation may introduce unsupported information and inconsistent coding. To address these challenges, we develop a theory-guided dual-encoding framework that integrates LLM-based semantic analysis with expert knowledge through two complementary mechanisms: theoretical alignment and verifiability. Drawing on information manipulation theory and interpersonal deception theory, we promote theoretical alignment through explicit construct boundaries, construct-guided reasoning, contrastive few-shot examples, and semantic verification. Verifiability anchors coding decisions to the original review through sentence-level assessment, verbatim evidence extraction, and source checks. The verified records are then transformed into theory-guided summaries and numerical indicators computed using fixed code. We evaluate the framework using three hotel-review datasets, five state-of-the-art pretrained encoders, and five input configurations. Relative to the review-text-only baseline, the full framework improves macro-F1 by 1.55 to 2.50 percentage points in the MAiDE-up fivefold evaluation and by 5.06 to 10.66 percentage points in cross-dataset tests. Component ablations support the complementary predictive value of the framework’s inputs. The study provides an auditable method for translating theoretical knowledge into predictive features and demonstrates improved detection and transfer across independently constructed hotel-review corpora.

\noindent\textbf{Keywords} fake review detection; large language models; theory-guided coding

\section{Introduction}
Online review systems help digital platforms reduce information asymmetry by conveying consumers' experiences with products and services \citep{Cui2012r273,Dellarocas2003r274,Forman2008r260,Ghose2011r272,Kokkodis2023r195,Neumann2023r194,Pavlou2006r196}. The effectiveness of these systems depends on review credibility. Fake reviews are inauthentic reviews intended to manipulate perceptions; they distort information signals and mislead consumers. Fake reviews compromise this information function and create incentives for sellers to compete through fabricated reputation rather than service quality \citep{Wang2025SelfInjecting,Gu2025ReviewManipulation}. Text-based detection is therefore an important component of review integrity, particularly when reliable information about reviewers or their interactions is unavailable.

Researchers, therefore, have devoted increasing attention to automated fake review detection. This research uses both linguistic features of review text and relationships among reviews and reviewers. Early studies identified deceptive reviews using lexical statistics and behavioral features \citep{Ott2011r215,Fei2013r202}. Subsequent work improved detection by learning text representations with neural networks and pretrained language models \citep{Ren2016r287,Salminen2022r296}. Graph neural networks and reviewer network models further exploit relationships among reviews and users to identify camouflaged behavior and coordinated manipulation \citep{Dou2020r203,Wu2024r268}.

Despite these advances, existing text-based detection approaches leave a gap between contextual representation and theoretically interpretable measurement. Handcrafted linguistic features make selected cues explicit, but predefined lexical and syntactic rules can miss relationships that require contextual interpretation, such as whether an evaluation is supported by a reported experience \citep{Ott2011r215,Fei2013r202}. Neural encoders capture richer contextual information, yet their latent representations do not explicitly connect theoretical constructs, textual evidence, and predictive features \citep{Ren2016r287,Salminen2022r296}. Training on review-level labels may also encourage reliance on vocabulary or writing styles specific to a corpus. Such associations can support prediction within familiar settings while limiting transfer when data-generating conditions change, consistent with the broader problem of shortcut learning \citep{Geirhos2020Shortcut}. These limitations motivate a coding approach that makes theoretically relevant properties explicit while retaining the contextual information in the original review.

Deception theories provide substantive guidance for constructing such representations. Information manipulation theory (IMT) examines how communicators manage the quantity, quality, relevance, and manner of information, while interpersonal deception theory (IDT) addresses strategic communication in interpersonal exchanges \citep{McCornack1992r255,Buller1996r254}. Adapted to review analysis, these perspectives motivate questions about expressed evaluations, reported experiential support, relationships between evaluations and reasons, and explicit guidance addressed to readers. Answering these questions requires interpreting relationships within the text. However, theoretical principles do not directly supply machine-readable measures: their application requires operational definitions and defensible judgments about which passages instantiate each construct. Building on prior theory-informed review detection \citep{Chernyaeva2025r276}, we focus on this measurement step, translating expert-specified concepts into source-linked semantic features.

Large language models (LLMs) are artificial intelligence (AI) systems that offer the contextual interpretation capabilities needed for this translation. Natural-language instructions allow researchers to specify coding criteria and identify concepts expressed through varied wording \citep{Ziems2024r313}. Their use nevertheless introduces measurement risks. Hallucinations can introduce details or interpretations unsupported by the review, distorting the resulting features \citep{Farquhar2024Hallucinations}. Stochastic generation can also produce different coding judgments for identical inputs, undermining consistency across repeated applications \citep{Reiss2023Reliability}. These errors can propagate into summaries, numerical indicators, and downstream predictions. Moreover, even a source-supported judgment may fail to correspond to the intended theoretical construct. Leveraging LLM semantic capabilities therefore requires controls over both the evidentiary basis and the theoretical interpretation of coding.

We incorporate these mechanisms into a theory-guided dual coding framework. One channel represents the original review using a pretrained text encoder. The other uses an LLM to identify ten expert-reviewed constructs and transform verified coding records into a theory-guided summary and numerical indicators calculated by fixed code. A classifier integrates the two channels, combining the review’s original linguistic content with its organization along theoretically specified dimensions. Experts define the measurement framework, the LLM applies it to text, and labeled training data determine how the resulting features contribute to authenticity prediction. This division of responsibilities preserves information outside the predefined constructs while keeping construct identification separate from outcome classification. This design motivates three research questions (RQs):

RQ1. Does adding LLM-based semantic coding guided by expert knowledge improve fake review detection beyond using the original review text alone?

RQ2. To what extent do predictive gains arise from the coding of theoretical knowledge, beyond the contribution of generic LLM-generated semantic information?

RQ3. Do the predictive advantages of theory-guided dual coding persist when the model is applied to an independently constructed review corpus?

This study aims to translate constructs from deception theory into textual features for fake review detection. The resulting approach connects theoretical definitions to source evidence and predictive inputs, providing an explicit basis for examining both what the additional representations capture and how they contribute to detection.

We evaluate the framework using three public hotel-review datasets, five state-of-the-art encoders, and five input configurations. The first experiment assesses predictive performance using grouped fivefold evaluation on 2,000 reviews from the Multilingual Deception Detection of AI-Generated Hotel Reviews (MAiDE-up) dataset, comparing the full framework with the review-text-only baseline, LLM augmentation through prompting without theoretical guidance, and configurations using extracted evidence or theory-guided summaries. The second experiment evaluates transferability by training on 1,280 reviews per fold from the opinion spam (OSPAM) corpus and testing on 640 reviews from the independently constructed FOUR-CITIES corpus. Relative to the review-text-only baseline, the full framework improves the macro-averaged F1 score (macro-F1) by 1.55 to 2.50 percentage points on MAiDE-up and by 5.06 to 10.66 percentage points in cross-dataset testing, with all gains significant after Holm adjustment. Comparisons between summaries and extracted evidence assess the value of information organization, while component ablations examine the incremental contributions of original text, summaries, and numerical indicators. Repeated annotation and training experiments further assess stability. Together, these evaluations establish the framework’s predictive value and transferability within the tested hotel-review settings.

This study makes several contributions. First, we develop a theory-guided dual coding framework that combines LLM semantic capabilities with expert knowledge. By integrating theoretical features with original-text representations, it advances theory-informed text prediction.
Second, we establish an auditable coding procedure linking theoretical judgments to source evidence. Explicit construct boundaries, verification, and fixed calculation rules make feature construction transparent and traceable.
Third, experiments across datasets and encoders demonstrate improved fake review detection. Ablation analyses assess component contributions, while cross-corpus tests support external validity within hotel-review settings.

\section{Literature Review}
\subsection{Fake Review Detection}
Fake reviews are crafted to resemble genuine accounts of consumption. Detecting them requires extracting cues that distinguish genuine from deceptive narratives \citep{Ott2011r215}. A central task in text-based detection is therefore to translate deception-related information into predictive features. Existing work has pursued two main approaches: handcrafted feature methods specify linguistic attributes in advance, whereas representation learning methods identify discriminative patterns from review text and labels \citep{Ren2016r287}. Both approaches broaden the information available to detection models. They also raise a common feature extraction question: how to capture the review content most relevant to deception and preserve its predictive value across data settings.

Handcrafted feature methods operationalize deception cues using word frequencies, lexicon categories, and syntactic statistics \citep{Ott2011r215}. In doing so, they reduce complex differences in content to surface linguistic attributes, providing a limited representation of discourse-level semantics \citep{Ren2016r287}. For example, sentiment-word frequencies capture positive wording, whereas identifying experiential support, evaluative reasons, and relationships among statements requires contextual interpretation. Reducing this information to word categories and frequencies discards potentially useful semantic content and restricts the classifier's use of deeper deception cues. This representational bottleneck has motivated a shift toward learning sentence and discourse representations \citep{Ren2016r287}.

Representation learning methods model contextual relationships through neural networks and pretrained encoders, extending feature extraction from predefined lexical measures to sentence and discourse semantics and improving fake review detection \citep{Ren2016r287,Tao2026r314}. When review authenticity supplies the main supervision signal, however, labels specify review-level classifications, and models learn features primarily from statistical associations between text and labels. This provides little explicit guidance for identifying particular deception constructs. Discriminative wording and expression patterns can support classification, whereas identifying how information is manipulated and how statements jointly form a deceptive narrative requires judgments about content at a higher level. Related research on false information shows that latent text representations mix syntactic, semantic, and task-irrelevant information, obscuring key content, and improves detection by explicitly modeling claim–evidence relationships \citep{Lee2024r283}. The direction of feature extraction thus matters: models need guidance in selecting content relevant to deception mechanisms from rich semantic information and converting it into useful predictive inputs.

Reliance on statistical patterns in training samples also makes predictive performance dependent on the data setting. Changes in review domains bring changes in vocabulary, topics, and expression, potentially weakening patterns learned from the original sample. \citeauthor{Ren2016r287}'s \citep{Ren2016r287} neural model achieved a within-domain macro-F1 of 73.4\% on doctor reviews; when trained on hotel reviews and tested on doctor reviews, its macro-F1 fell to 66.3\%. The authors linked this cross-domain difference to domain-specific vocabulary \citep{Ren2016r287}. \citet{JakharIndian2026Transfer} examined sequential transfer learning across service domains. Our transfer test holds the pretrained encoders fixed and measures the contribution of theory-guided features on an independently constructed hotel-review corpus. Moreover, evaluations that split each dataset into its own training and test sets assess performance within the corresponding data setting; cross-dataset transfer constitutes a separate evaluation task \citep{Tao2026r314}. Text feature construction therefore has two objectives: to capture key deception-related information in the current sample and to reduce reliance on domain-specific wording and expression patterns so as to improve detection across data settings.

These feature extraction and transfer challenges motivate the use of knowledge about deception mechanisms to guide text representation. Deception theories link linguistic behavior to communicators' information management strategies, providing a basis for identifying deception-related content and relationships. \citet{BanerjeeChua2017} derived review-level cues from deception theory and evaluated them across positive, negative, and moderate reviews. Later work applied information manipulation theory to detect manipulated reviews and used intersentence coherence to identify relevant content \citep{Chernyaeva2025r276,Tao2026r314}. \citet{Huang2026VerbalDeception} compared human- and LLM-authored fake reviews and found both shared and source-specific linguistic cues. We build on this line of research by defining coding rules for deception constructs and linking each positive judgment to a supporting excerpt. LLMs' ability to identify constructs in context provides a technical basis for this step \citep{Mousavi2026r315}. We examine how expert knowledge of deception mechanisms and LLM semantic analysis can jointly produce predictive inputs, and assess how this coding contributes to detection performance and predictive value across datasets.

\subsection{Large Language Models and Natural Language Processing}
Communicative intentions and abstract concepts are often expressed through context, narrative relationships, and implicit meaning. LLMs acquire linguistic knowledge through large-scale pretraining and use context to interpret new text, providing a basis for automating semantic tasks that have long relied on human judgment \citep{Brown2020r316,deKok2025r211}. These capabilities extend to complex text measurement. In psychological construct identification, LLMs have matched or exceeded established supervised learning methods while reducing requirements for large labeled datasets and specialized natural language processing (NLP) skills \citep{Mousavi2026r315}. LLM-based methods have also achieved high accuracy in identifying whether managers substantively answer questions during earnings conference calls \citep{deKok2025r211}. In corporate disclosures, \citet{Wang2026Obfuscation} used LLMs to score four dimensions of managerial obfuscation. These studies show how LLMs can measure concepts that depend on context, a capability we use to code deception constructs in individual review sentences.

As their semantic capabilities have expanded, LLMs have been used in text judgment, training data construction, and content organization. For text judgment, researchers use LLMs to identify topics, stances, and communication frames. \citet{Gilardi2023r279} found that zero-shot ChatGPT outperformed crowd workers on the tweet and news annotation tasks they examined. For training data construction, LLMs generate annotations and synthetic examples to support subsequent classifier training \citep{Ding2023r317,Li2023r318}. For content organization, models generate explanations of text attributes that assist open coding and complex content analysis \citep{Ziems2024r313}. The quality of LLM outputs therefore affects both the immediate text analysis and downstream learning based on those outputs.

Two model characteristics affect the quality of LLM judgments. First, annotation accuracy varies substantially across tasks. Replicating 27 annotation tasks across 11 datasets, \citet{Pangakis2025r319} found substantial variation in model performance; even after prompt optimization, automated annotations diverged considerably from human judgments on some tasks. For the same social media posts, \citet{Reiter2026Annotation} also found that LLM labels varied when the annotation task design changed. Second, models may overlook contextual conditions and evidence when drawing on internal knowledge. Research on reading comprehension and relation extraction shows that, when pretrained knowledge conflicts with the input context, models may favor prior knowledge and produce judgments that depart from the text \citep{Zhou2023r320}. Similar departures occur in summarization and question answering, where generated details or explanations lack support in the source, a phenomenon termed contextual hallucination \citep{Chuang2024r321}. For text coding, these characteristics create both identification errors and shifts in the evidentiary basis of judgments: a model may omit key content or apply general knowledge inappropriately to a particular statement.

Prior research has examined how theory guides annotation judgments and the selection of information for detection. Drawing on dual-process theory, \citet{Mousavi2026r315} studied how cognitive and affective capabilities influence psychological construct measurement and improved LLM annotation through cognitive–affective prompting. Drawing on the coherence principle of truth-default theory, \citet{Tao2026r314} used intersentence semantic similarity to identify high- and low-coherence content and select sentences useful for fake review detection. For this detection task, a further question is how to guide LLMs in interpreting theoretically specified deception cues, identifying them accurately in individual reviews, and translating them into information usable by a detection model. In biomedical entity recognition, \citet{Kim2026AnnotationGuidelines} found that adding annotation guidelines to prompts improved LLM annotations. We use deception construct definitions and decision boundaries to specify what the LLM should code in each sentence. This process requires a dedicated verification procedure to reduce construct misclassification and unsupported generation while preserving the conceptual meaning and textual basis of the coding.

We develop a text coding method that combines expert knowledge of theory with LLM capabilities. The method guides an LLM in interpreting relevant theories, identifying specific review content, and extracting supporting excerpts. Programmatic checks assess the completeness of coding records and the correspondence between evidence and source text, producing traceable records for subsequent information extraction. The LLM then integrates evidence into theory-guided summaries and, during development, assists in designing numerical indicators and their calculation code. Its interpretive and generative capabilities thus contribute to constructing predictive information. The summaries and numerical features enter the detection model alongside the original reviews. We assess their contribution through within-dataset comparisons, component ablations, and cross-dataset transfer tests, examining detection improvements and external validity.

\section{Research Method}
\subsection{Research Design}

LLM-based coding introduces risks that must be addressed before its outputs can serve as theoretical features. Hallucinations may introduce unsupported information, while stochastic generation may produce inconsistent judgments across repeated applications. Both can distort the representation of theoretically relevant properties and affect downstream prediction. We therefore organize the framework around two complementary mechanisms: verifiability and theoretical alignment.

Verifiability constrains the evidentiary basis of coding through sentence-level assessment, verbatim evidence extraction, and programmatic source checks. Theoretical alignment constrains interpretation through explicit construct definitions, boundary rules, construct-guided chain-of-thought prompting, and contrastive few-shot examples. Semantic verification subsequently examines whether the cited evidence satisfies the intended construct. Retained records link each judgment to its source excerpt and concise rationale, making feature construction auditable. These mechanisms are designed to reduce unsupported inference and inconsistent interpretation without assuming that coding becomes error-free or deterministic.

The design proceeds from expert specification to LLM coding, verification, feature construction, and prediction. Experts establish the codebook and coding boundaries. The LLM applies these materials to sentences interpreted in full-review context. Verified records are converted into theory-guided summaries and numerical indicators, which complement the original-review representation in the classifier. Coding materials and calculation rules are fixed before evaluation. Authenticity labels are excluded from construct coding and used to train the classifier, keeping theoretical measurement distinct from outcome prediction.

\subsection{Theoretical Foundations and Construct Decomposition}

We draw on information manipulation theory (IMT) and interpersonal deception theory (IDT) to guide review analysis. IMT explains information selection and presentation in terms of quantity, quality, relation, and manner \citep{McCornack1992r255}. IDT emphasizes strategic management of information, behavior, and image in deceptive communication \citep{Buller1996r254}. These theories guide what the coding should represent. Research on reviews, reported experiences, and persuasive language informs how those properties can be operationalized in review text.

This translation requires a distinction between theoretical relevance and textual observability. A review provides access to expressed evaluations, reported experiences, and recommendations, but not to the reviewer's complete experience or private intentions. The codebook therefore represents observable communication properties rather than directly labeling violations of conversational principles or deceptive intent. Four IMT-informed perspectives, Disclosure, Grounding, Relevance, and Clarity, organize the information conveyed. An IDT-informed perspective, Inducement, captures explicit attempts to guide readers' actions. Table~\ref{tab:theory} summarizes the mapping from theoretical motivation to observable coding.

Each construct has an operational definition, inclusion and exclusion rules, and contrasting examples. Constructs are coded independently, so a sentence can instantiate more than one construct. The perspectives are not mutually exclusive feature groups: evaluation–reason linkage, for example, informs both Grounding and Relevance. Appendix A provides operational definitions, codebook examples, and coding validation procedures (See the Supporting Information).

\begin{table}[htbp]

\caption{An IMT- and IDT-Guided Framework for Review Analysis}\label{tab:theory}
\centering\begin{tabular}{@{}>{\raggedright\arraybackslash}m{\dimexpr 0.1600\linewidth-0.6400\tabcolsep\relax}>{\raggedright\arraybackslash}m{\dimexpr 0.3100\linewidth-1.2400\tabcolsep\relax}>{\raggedright\arraybackslash}m{\dimexpr 0.5300\linewidth-2.1200\tabcolsep\relax}@{}}
\toprule
\textbf{Perspective} & \textbf{Observable focus} & \textbf{Sentence-level constructs} \\
\midrule
\textbf{Disclosure}\newline IMT quantity &  Distribution and coverage of stated evaluations \citep{McCornack1992r255}. & Positive evaluative expression; negative evaluative expression \citep{Schlosser2011r187}. \\\addlinespace[3pt]
\textbf{Grounding}\newline IMT quality & Reported details and experiences that provide a textual basis for evaluations \citep{McCornack1992r255}. & Strict factual detail; concrete experiential detail; sensory perceptual detail \citep{DePaulo2003r188}; first-person transactional experience \citep{Johnson1981r189,Ott2011r215}; evaluation–reason linkage \citep{Lantzy2021r190}. \\\addlinespace[3pt]
\textbf{Relevance}\newline IMT relation & Whether a stated reason addresses its associated evaluation \citep{McCornack1992r255}. & Evaluation–reason linkage \citep{Lantzy2021r190}. \\\addlinespace[3pt]
\textbf{Clarity}\newline IMT manner & Specificity of support and strength of evaluative wording, assessed separately \citep{McCornack1992r255}. & Unsupported generic evaluation \citep{Packard2021r191}; intensified evaluative presentation \citep{Moon2019r192}. \\\addlinespace[3pt]
\textbf{Inducement}\newline IDT informed &  Explicit recommendations, discouragement, or other guidance addressed to readers \citep{Buller1996r254}. & Behavioral inducement \citep{Packard2017r193}. \\
\bottomrule\end{tabular}
\end{table}

\subsection{Evidence-Constrained and Theory-Aligned Coding}

\subsubsection{Sentence-Level Construct Assessment}

For each target sentence and construct, the LLM receives the full review, the fixed construct definition, inclusion and exclusion criteria, contrastive examples, and an output schema. The task is to assess construct presence. A positive judgment requires a supporting excerpt copied from the source. The model also supplies a concise rationale identifying the applicable criterion and textual cue, together with a model-reported confidence score. These fields link the judgment to its textual evidence and the applicable coding rule.

\Needspace{8\baselineskip}
For sentence $s_{ij}$ in review $r_i$, the LLM applies the fixed coding specification $c_k$ for construct $k$ and returns the coding record
\begingroup
\setlength{\abovedisplayskip}{6pt}
\setlength{\belowdisplayskip}{6pt}
\setlength{\abovedisplayshortskip}{4pt}
\setlength{\belowdisplayshortskip}{4pt}
\begin{equation}
o_{ijk}=\bigl(a_{ijk},z_{ijk},q_{ijk},e_{ijk}\bigr)=\operatorname{LLM}\bigl(r_i,s_{ij},c_k\bigr).
\label{eq:coding}
\end{equation}
\endgroup
Here, $a_{ijk}$ denotes the coding rationale generated by the LLM under construct-guided chain-of-thought prompting, $z_{ijk}$ indicates the initial binary label for construct presence, $q_{ijk}$ is model-reported confidence, and $e_{ijk}$ is the verbatim supporting excerpt (an empty string for a negative label). After verification, the status is observed, absent, or unresolved. An observed construct must be supported by the excerpt and its relevant context. An absent status means that the available text does not meet the inclusion criteria. Unresolved records preserve uncertainty when the coding process cannot establish a defensible status. These statuses describe construct presence in the review text.

The prompt implements theoretical alignment through construct-guided chain-of-thought (CoT) prompting and contrastive few-shot examples. The CoT instruction structures the judgment around identifying the relevant claim or event, locating source evidence, checking the construct's inclusion and exclusion rules, and assigning a status. The model returns only a concise criterion-based rationale identifying the textual cue and applicable rule; this rationale is a coding justification, not a record of the model's internal reasoning. Few-shot examples make the same decision criteria concrete by contrasting inclusion, exclusion, and boundary cases. Review authenticity labels remain outside the prompt because the task concerns construct presence. Figure~\ref{fig:coding-prompt} presents the abbreviated coding prompt.

\begin{figure}[!htbp]  \centering \caption{Abbreviated Prompt for Sentence-Level Construct Coding}\label{fig:coding-prompt} \begin{minipage}{\linewidth} 
\begin{Verbatim}[fontsize=\small,formatcom=\ttfamily,baselinestretch=1.05,breaklines=true,breakanywhere=false,breaksymbolleft={},breaksymbolright={},frame=single,framesep=6pt,rulecolor=\color{codeborder},listparameters={\setlength{\topsep}{0pt}\setlength{\partopsep}{0pt}}]
Task: Assess whether each sentence instantiates the supplied construct.
Inputs: Full review and target sentence; fixed definition and inclusion/exclusion rules;
contrastive examples; JSON output specification.
Reasoning: 1. Interpret the construct's inclusion and exclusion rules.
2. Locate a candidate phrase/clause in the current sentence.
3. Explain the match or the reason for exclusion.
Evidence: For YES, copy the smallest supporting phrase/clause exactly;
for NO, return an empty evidence string.
Output: Return row_id, sentence_id, label, confidence, evidence, and
reasoning: {definition_match, matched_cue, decision_basis}.
Scope: Assess construct presence, not whether the review is truthful.
\end{Verbatim}
 \end{minipage} \end{figure}

Coding is anchored to the target sentence and interpreted in full-review context. Evidence must be copied from the source, and unsupported additions are excluded from feature construction. Boundary rules prevent external factual inference, treating unobserved content as deliberate omission, or inferring deceptive intent from evaluative wording. Reported experiences remain reviewer claims, and apparent contradictions are assessed under their stated conditions. 

Few-shot examples clarify difficult boundaries. We select development and training reviews that the original-review classifier either misclassifies in out-of-fold predictions or assigns scores near the decision threshold. We extract sentences from these reviews and use the codebook to select examples that illustrate construct inclusion and exclusion boundaries. Positive, negative, and boundary examples, together with labels, rationales, and key textual cues, enter the coding prompt as few-shot examples. These contrasts show why similar sentences receive different labels and guide the coding of new sentences.

\subsubsection{Verification and Audit Records}
Verification addresses record validity and semantic validity separately. Programmatic validation checks the required fields and the correspondence between quoted evidence and source text. These checks can detect malformed records or unsupported quotations, but they cannot establish that an excerpt meets a construct definition. Multimodel review therefore assesses the coding judgment against the definition, boundary rules, and evidence. Records that remain unresolved retain that status in the annotation record. Appendix A specifies the review procedure and the treatment of overlapping and unresolved labels (See the Supporting Information).

The retained record links a construct judgment to its sentence, excerpt, and rationale, allowing subsequent summaries and indicators to be examined against the source. This provides an auditable account of feature construction, rather than access to a model's internal reasoning. Verification reduces opportunities for unsupported generation and construct drift; it does not guarantee that all remaining judgments are correct.

\subsection{Review-Level Semantic and Numerical Features}
\subsubsection{Theory-Guided Summaries}

The verified coding records are converted into a review-level summary organized around Disclosure, Grounding, Relevance, Clarity, and Inducement. The summary prompt receives construct statuses and supporting excerpts and is instructed to use only those records. It combines overlapping evidence, retains material conditions and intensity, and preserves uncertainty. The summary prompt specifies five separate English paragraphs, one per dimension, with at most 20 words of summary text in each paragraph.

Summarization integrates the coded evidence into a representation usable by a text encoder. It can describe which evaluations have reported experiential support, whether stated reasons address those evaluations, and how the reviewer guides the reader. It cannot turn a lack of evidence into a claim that an experience did not occur. Comparisons involving omissions or contradictions require the relevant source statements and conditions to be present in the retained records. If those records are insufficient, the summary must remain descriptive rather than supply the missing relationship. Figure~\ref{fig:summary-prompt} presents the abbreviated summary prompt, and Appendix B provides the full template (See the Supporting Information).

\begin{figure}[!htbp]  \centering \caption{Abbreviated Prompt for Theory-Guided Summary Generation}\label{fig:summary-prompt} \begin{minipage}{\linewidth} 
\begin{Verbatim}[fontsize=\small,formatcom=\ttfamily,baselinestretch=1.05,breaklines=true,breakanywhere=false,breaksymbolleft={},breaksymbolright={},frame=single,framesep=6pt,rulecolor=\color{codeborder},listparameters={\setlength{\topsep}{0pt}\setlength{\partopsep}{0pt}}]
Task: Generate one evidence-based summary from ten construct annotations.
Inputs: Construct names, observed/absent/unresolved statuses, and supporting excerpts. Use only these records and treat experiences as reviewer-reported.
Evidence: Combine overlapping excerpts, preserve intensity, conditions and scope, report absent constructs as unobserved, and preserve uncertainty for unresolved records.
Disclosure: Describe reported experiences and positive–negative balance; identify omissions only with explicit evidence.
Grounding: Link reported details and experiences to evaluations; describe internal contradictions supported by the excerpts.
Relevance: Assess whether content concerns the hotel experience and reasons address their associated evaluations.
Clarity: Assess evaluation specificity and intensity separately, using related evidence across constructs to identify generic wording and concrete explanations.
Inducement: Describe reader-directed guidance and its experiential rationale; distinguish it from reviewer actions and staff instructions.
Output: Produce five separate English paragraphs, one per dimension, with at most 20 words of summary text in each paragraph. Begin with the main experiences and evaluations. Include [Disclosure], [Grounding], [Relevance], [Clarity], and [Inducement] exactly once each, immediately after the relevant clause. Output only the summary, omitting headings, lists, construct names, status codes, evidence IDs, and process explanations.
\end{Verbatim}
 \end{minipage} \end{figure}

\subsubsection{Numerical Indicators}

Numerical indicators provide a complementary representation of the coded information. Drawing on indicators used in prior fake-review detection and related deception research, we select and adapt twenty numerical indicators to complement the semantic representations. These indicators are calculated from verified construct annotations and their supporting excerpts extracted from the original reviews. Construct labels identify the relevant information, while source excerpts and sentence identifiers establish its textual basis and location. The operational definitions, formulas, and calculation code are fixed before experimentation, and indicator values are computed programmatically rather than assigned by the LLM.

Each sentence is counted at most once per construct, and sentence identifiers determine co-occurrence. Indicators measuring evaluation–reason linkage require explicit linkage annotations; co-occurrence alone does not establish support. Unresolved statuses remain in the annotation records but are treated as zero for counting. Zero denominators or missing required inputs yield missing values, whereas valid zero numerators yield zero. Appendix C provides the indicator definitions and calculation formulas (See the Supporting Information).

\subsection{Integration with Pretrained Text Encoders}

For the full configuration, the pretrained text encoder separately embeds the original review and each of the five summary views. The classifier receives the original-review embedding, the five summary-view embeddings, and the preprocessed numerical indicators. A multilayer perceptron (MLP) learns the relationship between these inputs and the genuine/fake outcome. Theory specifies what the additional features represent; the labeled training data determine how those features contribute to prediction. Algorithm~\ref{alg:hybrid} summarizes the procedure. Appendices C and D report the numerical indicators and experimental settings (See the Supporting Information).

\begingroup
\setlength{\intextsep}{4pt}
\begin{algorithm}[H]
\caption{Theory-Guided Coding}\label{alg:hybrid}
\begin{spacing}{0.95}\footnotesize\setlength{\parskip}{0pt}
\begin{algorithmic}[1]
\Require Reviews $R=\{r_i\}_{i=1}^{N}$; fixed codebook $C=\{c_k\}_{k=1}^{K}$; indicator-design prompt $p_{\mathrm{num}}$; frozen encoder $\mathrm{Enc}_{\theta}$; 
\Statex \textit{Sentence-level coding and evidence verification}
\For{$i=1,\ldots,N$}
  \State $(s_{i1},\ldots,s_{iS_i})\gets\operatorname{Split}(r_i)$
  \For{$j=1,\ldots,S_i$}
    \For{$k=1,\ldots,K$}
      \State $o_{ijk}\gets\operatorname{LLM}(r_i,s_{ij},c_k)$
      \State $(Y_i[j,k],E_i[j,k])\gets\operatorname{Validation}(o_{ijk},s_{ij},c_k)$
    \EndFor
  \EndFor
\EndFor
\Statex \textit{Indicator design and code generation: development only}
\State $(\mathcal{I},g)\gets\operatorname{LLM\_DesignAndCode}(C,Y_{\mathrm{dev}},E_{\mathrm{dev}},p_{\mathrm{num}})$
\State Fix indicator definitions $\mathcal{I}$ and calculation code $g$ for subsequent reviews
\Statex \textit{Text vectorization and numerical indicator calculation}
\For{$i=1,\ldots,N$}
  \State $t_i\gets\operatorname{LLM\_Summary}(C,Y_i,E_i)$
  \State $h_i^{r}\gets\operatorname{Encode}  (\mathrm{Enc}_{\theta},r_i)$  \# Encoder for raw review
  \State $h_i^{t}\gets\operatorname{Encode}(\mathrm{Enc}_{\theta},t_i)$ \# Encoder for summary
  \State $n_i\gets g(Y_i, E_i, \mathcal{I}) $ \# Calculation for numerical indicators
\EndFor
\Statex \textit{Integration with pretrained text encoders}
\For{$i=1,\ldots,N$}
 \State $X_i\gets\operatorname{Combine}(h_i^t, h_i^r, n_i)$
\EndFor
\end{algorithmic}
\vspace{2pt}
\end{spacing}
\end{algorithm}
\endgroup

\section{Experimental Design and Results}
We evaluate whether theory-guided dual coding improves fake review detection, examine the sources of performance gains, and assess whether theory-guided coding improves external validity in cross-dataset tests. We compare five input configurations in two main experiments and use ablations to examine the role of each input type (Table~\ref{tab:inputs}).

First, we test whether theory-guided coding improves classification based on review text. Experiment 1 uses MAiDE-up to compare the baseline using only the original review text (G1) with the full information (G3), which combines review text, theory-guided summaries, and numerical indicators. Groups use the same data splits and are evaluated on the five held-out folds to assess the additional detection value of theory-guided features. We repeat the comparison with five pretrained encoders to examine whether the gains persist across text representations.

Second, we use two types of controls and component ablations to examine the sources of these gains. G2 combines review text with text generated by prompting an LLM without theoretical guidance. Comparing G3 with G2 assesses the gain from the full method over the baseline without theoretical guidance. G4 directly uses supporting excerpts extracted during sentence-level coding, whereas G5 uses theory-guided summaries generated from the same coding records. These groups share numerical indicators and use the same text encoders, classifier training settings, and evaluation conditions. Their comparison tests whether theory-guided summarization improves detection after construct evidence has been extracted.

We also conduct a separate ablation analysis, removing review text, theory-guided summaries, or numerical indicators from the full input configuration and retraining the classifier in the cross-dataset setting. This comparison assesses the incremental value of each input type when the other inputs are retained.

Finally, we assess external validity through OSPAM to FOUR-CITIES transfer tests. Models are trained on OSPAM and tested on the independently constructed FOUR-CITIES corpus. The G3–G1 comparison assesses whether theory-guided dual coding improves detection on the independent corpus. The G3–G2 and G5–G4 comparisons examine the cross-dataset gains from the full method and the summarization step, respectively. Repeated annotation and training experiments assess stability.

\begin{table}[htbp]
  \centering  \caption{Experimental Input Configurations}\label{tab:inputs}   \noindent\begin{tabularx}{\linewidth}{@{}l*{5}{>{\centering\arraybackslash}X}@{}} \toprule Group & Original review text & LLM-generated text without theoretical guidance & Construct evidence & Theory-guided summary & Numerical indicators \\ \midrule G1 & $\checkmark$ &  &  &  &  \\ G2 & $\checkmark$ & $\checkmark$ &  &  &  \\ G3 & $\checkmark$ &  &  & $\checkmark$ & $\checkmark$ \\ G4 &  &  & $\checkmark$ &  & $\checkmark$ \\ G5 &  &  &  & $\checkmark$ & $\checkmark$ \\ \bottomrule \end{tabularx} \par\vspace{4pt} {\raggedright\noindent\small\textit{Note.} $\checkmark$ indicates an included input.\par} \end{table}

\subsection{Datasets}
We use three public hotel review datasets to evaluate detection performance and cross-dataset transferability. Experiment 1 uses all 2,000 reviews in the full English version of MAiDE-up, comprising genuine human-written reviews from Booking.com and fake reviews generated by GPT-4 \citep{Ignat2025r297}. Reviews linked by hotel membership or exact text duplication form 99 groups. We use five fixed folds that keep groups intact, with 1,600 reviews in the outer training portion and 400 for evaluation in each fold. Tables~\ref{tab:maide-results} and~\ref{tab:maide-tests} report results pooled across the five held-out folds.

Experiment 2 assesses external validity using independently constructed review corpora. We use five fixed folds from the original 1,600 OSPAM reviews, with 1,280 training reviews per fold. OSPAM contains genuine reviews from travel review platforms and crowd-written fake reviews, with both positive and negative sentiment \citep{Ott2011r215,Ott2013r269}. Models are then tested on the 640 reviews in FOUR-CITIES. This test set covers eight hotels in four cities and contains 320 genuine reviews sampled from TripAdvisor and 320 crowd-written fake reviews, all with positive sentiment \citep{Li2013r270}. All five encoders use the OSPAM to FOUR-CITIES transfer direction. Within each encoder, input configurations use the same training and test sets. Appendix~D.4 describes the OSPAM training splits and the FOUR-CITIES test set (See the Supporting Information).

\subsection{Text Encoders and Classifiers} Sentence-level construct coding uses GPT-5.6 Terra, and low-confidence judgments are reviewed by the eight LLMs listed in Appendix A, with temperature set to 0.85 for all calls (See the Supporting Information).\par
We use five pretrained text encoders: Sentence-BERT (SBERT) \citep{Reimers2019r299}, with a backbone based on masked and permuted language modeling (MPNet), MiniLM-L6, MiniLM-L12, and two encoders trained on question–answer (QA) pairs, QA--DistilBERT and QA--MiniLM-L6. SBERT serves as our primary benchmark. MPNet outperformed comparably sized models based on Bidirectional Encoder Representations from Transformers (BERT) and the Robustly Optimized BERT Pretraining Approach (RoBERTa) on language understanding benchmarks, and prior work has used SBERT embeddings to detect AI-generated reviews \citep{Song2020MPNet,Thevakumar2025r295}. MiniLM-L6 and MiniLM-L12 allow us to examine whether the gains from theory-guided coding hold at two depths within the same model family \citep{Muennighoff2023MTEB}. We include QA--DistilBERT because a DistilBERT-based classifier outperformed BERT and RoBERTa baselines in detecting ChatGPT-rephrased reviews \citep{AlQadi2025DistilBERT}. QA--MiniLM-L6 adds a separately trained six-layer MiniLM checkpoint, extending the comparison to another representation within the same model family.

All five encoders remain frozen during classifier training. We obtain text vectors for each group, add numerical indicators as specified by the input configuration, and perform binary classification using an MLP. For a fair comparison, all groups use identical data splits, random seeds, and classifier training settings within each encoder, experiment, and fold. The main tables compare the complete detection workflows, whereas ablations examine the roles of individual inputs. Appendix D describes the training procedures (See the Supporting Information).

\subsection{Evaluation Metrics and Statistical Tests}
We evaluate detection using accuracy and macro-F1, with macro-F1 as the primary comparison metric. Between-group differences are assessed using paired bootstrap tests on held-out predictions for within-dataset evaluation and target-domain predictions for cross-dataset evaluation. Predicted probabilities are averaged across random seeds before resampling. The tests resample MAiDE-up groups within outer folds and FOUR-CITIES distinct review texts within city and authenticity strata, using matched indices across configurations. We apply Holm adjustment to p-values. Appendix D reports sample sizes, prediction aggregation, and resampling settings (See the Supporting Information).

The G5–G1 comparison on MAiDE-up tests whether theory-guided summaries and numerical indicators alone retain detection performance close to that of the original-review baseline. We use a noninferiority test with a margin of a 2-percentage-point decrease in macro-F1. Other comparisons test whether a configuration outperforms its control. Appendix D specifies prediction aggregation and resampling (See the Supporting Information).

\subsection{Experiment 1: Detection Performance of Theory-Guided Dual Coding}
Theory-guided dual coding significantly outperforms the original-review baseline with all five encoders. In the MAiDE-up fivefold evaluation, the full method (G3) achieves the highest accuracy and macro-F1 among the five configurations. Relative to the original-review baseline (G1), macro-F1 increases by 1.55 to 2.50 percentage points, with all differences statistically significant (Holm-adjusted $p < 0.05$; \mbox{Tables~\ref{tab:maide-results} and~\ref{tab:maide-tests}}).

\begin{table}[htbp]
\caption{Results on MAiDE-up Fivefold Evaluation (2,000 out-of-fold predictions)}\label{tab:maide-results}
\centering\small
\setlength{\tabcolsep}{2.1pt}
\begin{tabular*}{\linewidth}{@{\extracolsep{\fill}}l*{5}{cc}@{}}
\toprule
Group & \multicolumn{2}{c}{SBERT} & \multicolumn{2}{c}{MiniLM-L6} & \multicolumn{2}{c}{MiniLM-L12} & \multicolumn{2}{c}{QA--DistilBERT} & \multicolumn{2}{c}{QA--MiniLM-L6} \\
\cmidrule(lr){2-3}\cmidrule(lr){4-5}\cmidrule(lr){6-7}\cmidrule(lr){8-9}\cmidrule(lr){10-11}
 & Accuracy & F1 & Accuracy & F1 & Accuracy & F1 & Accuracy & F1 & Accuracy & F1 \\
\midrule
G1 & 92.10 & 92.10 & 92.00 & 92.00 & 91.15 & 91.15 & 91.95 & 91.95 & 91.20 & 91.20 \\
G2 & 91.30 & 91.30 & 91.20 & 91.20 & 90.90 & 90.90 & 91.10 & 91.10 & 90.25 & 90.25 \\
G3 & \textbf{93.65} & \textbf{93.65} & \textbf{93.65} & \textbf{93.65} & \textbf{93.65} & \textbf{93.65} & \textbf{93.70} & \textbf{93.70} & \textbf{92.80} & \textbf{92.80} \\
G4 & 90.20 & 90.20 & 90.35 & 90.35 & 89.55 & 89.55 & 90.30 & 90.30 & 90.35 & 90.35 \\
G5 & 93.30 & 93.30 & 91.90 & 91.90 & 92.00 & 92.00 & 92.45 & 92.45 & 91.65 & 91.65 \\
\bottomrule\end{tabular*}
\par\smallskip\begin{minipage}{\linewidth}\small\textit{Notes.} Accuracy and macro-F1 (F1) are percentages. Bold identifies the highest macro-F1 for each encoder.\end{minipage}
\end{table}

The full method also significantly outperforms the baseline without theoretical guidance. Relative to G2, which combines review text with LLM-generated text without theoretical guidance, G3 improves macro-F1 by 2.35 to 2.75 percentage points across the five encoders; all differences are statistically significant (Table~\ref{tab:maide-tests}). This comparison captures the overall detection gain from the full method over the baseline without theoretical guidance.

\begin{table}[htbp]
\caption{Between-Group Comparisons on MAiDE-up Fivefold Evaluation}\label{tab:maide-tests}
\centering\small
\setlength{\tabcolsep}{2.1pt}
\begin{tabular*}{\linewidth}{@{\extracolsep{\fill}}l*{5}{cc}@{}}
\toprule
Comparison & \multicolumn{2}{c}{SBERT} & \multicolumn{2}{c}{MiniLM-L6} & \multicolumn{2}{c}{MiniLM-L12} & \multicolumn{2}{c}{QA--DistilBERT} & \multicolumn{2}{c}{QA--MiniLM-L6} \\
\cmidrule(lr){2-3}\cmidrule(lr){4-5}\cmidrule(lr){6-7}\cmidrule(lr){8-9}\cmidrule(lr){10-11}
 & $\Delta$ F1 & $p_{\mathrm{Holm}}$ & $\Delta$ F1 & $p_{\mathrm{Holm}}$ & $\Delta$ F1 & $p_{\mathrm{Holm}}$ & $\Delta$ F1 & $p_{\mathrm{Holm}}$ & $\Delta$ F1 & $p_{\mathrm{Holm}}$ \\
\midrule
G3$-$G1 & $+1.55$ & 0.0111 & $+1.65$ & 0.0090 & $+2.50$ & 0.0003 & $+1.75$ & 0.0006 & $+1.60$ & 0.0084 \\
G3$-$G2 & $+2.35$ & 0.0003 & $+2.45$ & 0.0002 & $+2.75$ & 0.0002 & $+2.60$ & 0.0002 & $+2.55$ & 0.0003 \\
G5$-$G4 & $+3.10$ & 0.0002 & $+1.55$ & 0.0108 & $+2.45$ & 0.0003 & $+2.15$ & 0.0006 & $+1.30$ & 0.0145 \\
G5$-$G1 & $+1.20$ & 0.0467\textsuperscript{†} & $-0.10$ & 0.0090 & $+0.85$ & 0.0003 & $+0.50$ & 0.0002 & $+0.45$ & 0.0002 \\
\bottomrule\end{tabular*}
\par\smallskip\begin{minipage}{\linewidth}\small\textit{Notes.} $\Delta$ F1 is the macro-F1 difference in percentage points. $p_{\mathrm{Holm}}$ denotes the Holm-adjusted $p$-value. Holm adjustments use the unrounded bootstrap $p$-values. The table reports adjusted $p$-values to four decimal places. \textsuperscript{†} For SBERT, the G5–G1 entry reports a superiority test. The other G5–G1 entries report noninferiority tests with a margin of −2 percentage points.\end{minipage}
\end{table}

After sentence-level construct extraction, theory-guided summarization improves detection relative to using supporting excerpts directly. G4 uses construct evidence as its text input, whereas G5 uses summaries incorporating theoretical analysis; both use the same numerical indicators. G5 achieves higher macro-F1 than G4 with all five encoders, with gains of 1.30 to 3.10 percentage points and significant differences for all five encoders (Table~\ref{tab:maide-tests}). These results support generating theory-guided summaries after evidence extraction to improve authenticity classification.

Theory-guided summaries and numerical indicators also have discriminative value on their own. G5, which uses only these two feature types, differs from G1 by $-0.10$ to $+1.20$ macro-F1 percentage points. All five encoders meet the prespecified noninferiority criterion. For SBERT, G5 improves macro-F1 by 1.20 percentage points over G1 (Holm-adjusted superiority $p = 0.0467$, Tables~\ref{tab:maide-results} and~\ref{tab:maide-tests}).

\subsection{Experiment 2: Cross-Dataset Transferability of Theory-Guided Dual Coding}
Experiment 2 tests whether theory-guided dual coding improves external validity in cross-dataset fake review detection. For each of the five encoders, models are trained on 1,280 OSPAM reviews per fold and tested on 640 FOUR-CITIES reviews, using the same OSPAM to FOUR-CITIES transfer direction.

G5, using only theory-guided summaries and numerical indicators, significantly outperforms the original-review baseline (G1) in the cross-dataset test. Macro-F1 increases by 5.63 to 12.59 percentage points across the five encoders, with all differences statistically significant (Tables~\ref{tab:transfer-results} and~\ref{tab:transfer-tests}). The stronger performance of theory-guided features on the independent test corpus supports their contribution to external validity in this transfer setting.

Consistent with Experiment 1, the full method significantly outperforms both the original-review baseline and the baseline without theoretical guidance in the cross-dataset test. G3 improves macro-F1 over G1 by 5.06 to 10.66 percentage points and over G2 by 4.66 to 9.44 percentage points. All differences are statistically significant across the five encoders (Tables~\ref{tab:transfer-results} and~\ref{tab:transfer-tests}), indicating that the full method retains its detection advantage on an independently constructed corpus. G5 further outperforms G4 by 4.61 to 12.41 percentage points in macro-F1, with significant differences for all encoders, supporting the value of theory-guided summaries in cross-dataset detection.

\begin{table}[htbp]
\caption{Results on OSPAM to FOUR-CITIES Transfer (640 released records)}\label{tab:transfer-results}
\centering\small
\setlength{\tabcolsep}{2.1pt}
\begin{tabular*}{\linewidth}{@{\extracolsep{\fill}}l*{5}{cc}@{}}
\toprule
Group & \multicolumn{2}{c}{SBERT} & \multicolumn{2}{c}{MiniLM-L6} & \multicolumn{2}{c}{MiniLM-L12} & \multicolumn{2}{c}{QA--DistilBERT} & \multicolumn{2}{c}{QA--MiniLM-L6} \\
\cmidrule(lr){2-3}\cmidrule(lr){4-5}\cmidrule(lr){6-7}\cmidrule(lr){8-9}\cmidrule(lr){10-11}
 & Accuracy & F1 & Accuracy & F1 & Accuracy & F1 & Accuracy & F1 & Accuracy & F1 \\
\midrule
G1 & 64.84 & 63.83 & 70.47 & 69.26 & 67.50 & 64.71 & 67.97 & 65.86 & 68.91 & 67.63 \\
G2 & 65.94 & 65.05 & 70.62 & 69.66 & 69.06 & 67.16 & 68.91 & 66.97 & 67.97 & 66.52 \\
G3 & 74.84 & 74.49 & 74.84 & 74.32 & 73.12 & 71.97 & 74.53 & 73.65 & 73.44 & 72.75 \\
G4 & 65.94 & 64.01 & 71.56 & 70.99 & 69.06 & 67.31 & 67.66 & 65.75 & 67.97 & 66.86 \\
G5 & \textbf{76.56} & \textbf{76.42} & \textbf{75.78} & \textbf{75.60} & \textbf{74.06} & \textbf{73.47} & \textbf{76.41} & \textbf{76.10} & \textbf{73.59} & \textbf{73.26} \\
\bottomrule\end{tabular*}
\par\smallskip\begin{minipage}{\linewidth}\small\textit{Notes.} Accuracy and macro-F1 (F1) are percentages. Bold identifies the highest macro-F1 for each encoder.\end{minipage}
\end{table}

\begin{table}[htbp]
\caption{Between-Group Comparisons on OSPAM to FOUR-CITIES Transfer}\label{tab:transfer-tests}
\centering\small
\setlength{\tabcolsep}{2.1pt}
\begin{tabular*}{\linewidth}{@{\extracolsep{\fill}}l*{5}{cc}@{}}
\toprule
Comparison & \multicolumn{2}{c}{SBERT} & \multicolumn{2}{c}{MiniLM-L6} & \multicolumn{2}{c}{MiniLM-L12} & \multicolumn{2}{c}{QA--DistilBERT} & \multicolumn{2}{c}{QA--MiniLM-L6} \\
\cmidrule(lr){2-3}\cmidrule(lr){4-5}\cmidrule(lr){6-7}\cmidrule(lr){8-9}\cmidrule(lr){10-11}
 & $\Delta$ F1 & $p_{\mathrm{Holm}}$ & $\Delta$ F1 & $p_{\mathrm{Holm}}$ & $\Delta$ F1 & $p_{\mathrm{Holm}}$ & $\Delta$ F1 & $p_{\mathrm{Holm}}$ & $\Delta$ F1 & $p_{\mathrm{Holm}}$ \\
\midrule
G3$-$G1 & $+10.66$ & 0.0002 & $+5.06$ & 0.0014 & $+7.26$ & 0.0003 & $+7.79$ & 0.0002 & $+5.12$ & 0.0009 \\
G3$-$G2 & $+9.44$ & 0.0002 & $+4.66$ & 0.0020 & $+4.81$ & 0.0017 & $+6.68$ & 0.0002 & $+6.23$ & 0.0008 \\
G5$-$G4 & $+12.41$ & 0.0002 & $+4.61$ & 0.0026 & $+6.16$ & 0.0004 & $+10.35$ & 0.0002 & $+6.40$ & 0.0008 \\
G5$-$G1 & $+12.59$ & 0.0002 & $+6.34$ & 0.0008 & $+8.76$ & 0.0002 & $+10.24$ & 0.0002 & $+5.63$ & 0.0009 \\
\bottomrule\end{tabular*}
\par\smallskip\begin{minipage}{\linewidth}\small\textit{Notes.} $\Delta$ F1 is the macro-F1 difference in percentage points.\end{minipage}
\end{table}

\subsection{Ablation Analysis: Contributions of Individual Inputs}
We conduct a separate ablation analysis using all 640 FOUR-CITIES reviews as the target set. The full ablation configuration uses 20 numerical indicators. Each comparison removes one input type and refits the affected classifier branches and fusion weights. Table~\ref{tab:ablation} compares each reduced configuration with the full configuration in this analysis.

\begin{table}[htbp]
\caption{Cross-Dataset Ablation Results with 20 Numerical Indicators}\label{tab:ablation}
\centering\small
\begin{tabular*}{\linewidth}{@{\extracolsep{\fill}}lccccc@{}}
\toprule
Configuration & SBERT & MiniLM-L6 & MiniLM-L12 & QA--DistilBERT & QA--MiniLM-L6 \\
\midrule
Full input & 76.38 & 76.83 & 76.64 & 75.87 & 74.45 \\
Without indicators & 75.38 & 75.97 & 75.48 & 75.21 & 72.99 \\
Without summary & 68.72 & 74.81 & 74.62 & 73.17 & 71.64 \\
Without review text & 77.54 & 77.24 & 74.83 & 77.36 & 75.27 \\
\bottomrule\end{tabular*}
\par\smallskip\begin{minipage}{\linewidth}\small\textit{Notes.} Values are macro-F1 (\%).\end{minipage}
\end{table}

Removing the theory-guided summary reduced macro-F1 by 7.66 percentage points for SBERT and by 2.02 to 2.81 points for the other four encoders. Removing the numerical indicators reduced macro-F1 by 1.00 points for SBERT and by 0.66 to 1.46 points for the other four encoders.

\subsection{Robustness Analysis: Stability Across Repeated Annotation and Training}
We conduct three repeated experiments on MAiDE-up to examine how variation in LLM annotations affects detection. Each run independently annotates all 2,000 reviews, generates the corresponding summaries and numerical features, and retrains the G3 classifiers under the same grouped fivefold evaluation. We compare accuracy and review-level predictions across runs.

Detection accuracy remains stable across the three runs. Mean accuracy ranges from 92.85\% to 93.80\% across encoders, and the sample standard deviation (SD) across runs ranges from 0.13 to 0.74 percentage points (Table~\ref{tab:stability}).

\begin{table}[!htbp]

\caption{Accuracy Across Three Repeated Experiments}\label{tab:stability}
\centering
\begin{tabular*}{\linewidth}{@{\extracolsep{\fill}}lccccc@{}}
\toprule
\textbf{Model} & \textbf{Run 1} & \textbf{Run 2} & \textbf{Run 3} & \textbf{Mean} & \textbf{SD} \\
\midrule
SBERT & 93.70\% & 93.65\% & 94.05\% & 93.80\% & 0.22 \\
MiniLM-L6 & 92.60\% & 93.90\% & 93.85\% & 93.45\% & 0.74 \\
MiniLM-L12 & 93.45\% & 93.65\% & 93.40\% & 93.50\% & 0.13 \\
QA--DistilBERT & 92.70\% & 93.90\% & 93.55\% & 93.38\% & 0.62 \\
QA--MiniLM-L6 & 92.20\% & 93.15\% & 93.20\% & 92.85\% & 0.56 \\
\bottomrule\end{tabular*}
\par\smallskip\begin{minipage}{\textwidth}\textit{Notes.} Accuracy values are percentages. SD is reported in percentage points. This robustness experiment is conducted separately. Mean accuracy and SD are calculated from the three runs, using n − 1 in the variance denominator. Section D.7 describes the independent repeated runs.\end{minipage}
\end{table}

Predictions for individual reviews also show high agreement across runs. Construct annotation agreement, calculated over 20,000 review–construct judgments per pair of runs using the three statuses of observed, absent, and unresolved (UNKNOWN), ranges from 92.77\% to 93.00\% (Cohen's $\kappa$ = 0.8570–0.8613). Agreement on final genuine/fake predictions ranges from 94.30\% to 95.30\% (Table~\ref{tab:agreement}). The method thus produces stable authenticity predictions despite variation in construct annotations across repeated calls.

\begin{table}[!htbp]

\caption{Prediction Agreement Across Three Repeated Experiments}\label{tab:agreement}
\centering
\begin{tabular*}{\linewidth}{@{\extracolsep{\fill}}lccc@{}}
\toprule
\textbf{Model} & \textbf{Runs 1 and 2} & \textbf{Runs 1 and 3} & \textbf{Runs 2 and 3} \\
\midrule
SBERT & 94.45\% & 94.65\% & 94.30\% \\
MiniLM-L6 & 95.20\% & 95.15\% & 94.85\% \\
MiniLM-L12 & 95.30\% & 95.15\% & 94.85\% \\
QA--DistilBERT & 94.80\% & 94.45\% & 95.25\% \\
QA--MiniLM-L6 & 95.05\% & 94.70\% & 95.05\% \\
\bottomrule\end{tabular*}
\par\smallskip\begin{minipage}{\textwidth}\textit{Notes.} Agreement is the proportion of the 2,000 MAiDE-up reviews assigned the same genuine/fake prediction in two runs.\end{minipage}
\end{table}

\section{Conclusion}

This study develops a theory-guided dual coding framework that combines LLM semantic analysis with expert knowledge to improve fake review detection. The framework translates theoretical constructs into source-linked coding records, summaries, and numerical indicators, which complement representations of the original review text. Across five frozen encoders, the full framework improves macro-F1 by 1.55–2.50 percentage points on MAiDE-up and by 5.06–10.66 percentage points in the OSPAM-to-FOUR-CITIES transfer test. These findings demonstrate the predictive value of the framework and its transferability across independently constructed hotel-review corpora.

\subsection*{Theoretical and Practical Implications}

The study contributes to research on theory-guided text representation by showing how human theoretical knowledge can be operationalized through LLM semantic coding. Construct definitions and decision boundaries guide information extraction, while supporting excerpts connect abstract concepts to observable text. This approach extends the application of deception theories to predictive feature construction and broadens the use of LLMs as intermediaries between expert knowledge and downstream classification.

The findings also provide evidence that explicitly organized theoretical representations can complement pretrained text representations. Component analyses clarify the contributions of summaries and numerical indicators, while cross-dataset tests establish their predictive relevance beyond the original corpus.

For platform managers, the framework supplements text-based detection with interpretable information that can be traced back to supporting evidence in the original review text. By combining expert knowledge with managerial experience, this approach can improve fake review detection. In our experiments, incorporating theory-guided features significantly improved detection performance, with gains that carried over to an independently constructed review corpus, supporting the external validity of the approach. Platforms can translate expert judgment and managers’ accumulated review moderation experience into explicit coding rules to improve fake review moderation and support robust application across domains. The resulting transparency can also help platform managers assess the effectiveness of their moderation strategies and refine them over time.

\subsection{Limitations and Future Directions}

The empirical scope of this study is limited to English-language hotel reviews. Although the datasets encompass both crowd-written and AI-generated deceptive reviews, the cross-dataset evaluation examines a single transfer direction, and the target corpus contains only positive reviews. The findings therefore establish transferability within a specific review setting. Future research could examine additional product categories, languages, and independently collected platform data to determine which theoretical constructs retain predictive value across contexts. Evaluations that distinguish review authenticity from human or machine authorship would also clarify the extent to which the framework captures deception-related information beyond differences in how reviews are produced.

The theoretical representation depends on the constructs selected and their operationalization. The evidence supports the proposed coding framework; further matched comparisons can isolate the incremental contribution of theoretical specification. IMT and IDT provide useful perspectives on information organization and strategic communication, but the ten constructs do not exhaust the possible manifestations of deceptive reviewing. Moreover, reported experiential detail and evaluative support describe properties of the text; their presence does not verify the underlying consumption experience. Future research could examine alternative theoretical specifications and assess whether additional constructs improve detection while preserving clear coding boundaries. Integrating textual coding with transaction records or reviewer behavior could further connect communication properties to independent evidence about authenticity.

Finally, coding quality also remains dependent on LLM judgments. Source matching and multimodel verification make those judgments inspectable, while repeated annotation evaluates consistency. Independent expert annotation is needed to assess how accurately the model applies the intended construct definitions. Future research could establish adjudicated coding benchmarks, examine errors separately at the construct and summary levels, and evaluate sensitivity to model versions, prompts, and the treatment of unresolved judgments. These analyses would help identify which stages require human review and which can be automated reliably.
\FloatBarrier
\section*{Supporting Information}
Appendices A--D cover the codebook, prompts, numerical indicator definitions, and experimental settings.
\section*{Acknowledgments}
This work was supported by the National Natural Science Foundation of China under grant 92301259.
\section*{Data availability}
Data will be made available on request.
\Needspace{7\baselineskip}
\section*{Conflict of interest}
Lizheng Wang reports financial support was provided by National Natural Science Foundation of China. If there are other authors, they declare that they have no known competing financial interests or personal relationships that could have appeared to influence the work reported in this paper.

\FloatBarrier\Needspace{9\baselineskip}
\clearpage
\appendix
\renewcommand{\thetable}{\Alph{section}.\arabic{table}}
\counterwithin*{table}{section}
\renewcommand{\theHtable}{\theHsection.\arabic{table}}
\section*{Supporting Information}
\section{Theoretical Coding Rules and Quality Control}
\subsection{Ten Constructs and Their Operational Definitions}
The ten constructs are assessed independently, and a sentence or passage may instantiate more than one construct. Source sentences are deduplicated within each construct and counted separately across constructs.

\Needspace{0.25\textheight}
\begingroup

\begin{longtable}{@{}>{\raggedright\arraybackslash}p{\dimexpr 0.0800\textwidth-0.3200\tabcolsep\relax}>{\raggedright\arraybackslash}p{\dimexpr 0.3200\textwidth-1.2800\tabcolsep\relax}>{\raggedright\arraybackslash}p{\dimexpr 0.6000\textwidth-2.4000\tabcolsep\relax}@{}}
\caption{Sentence-Level Constructs and Operational Definitions}\label{tab:constructs}\\
\toprule
\textbf{ID} & \textbf{Construct} & \textbf{Operational definition} \\
\midrule
\endfirsthead
\multicolumn{3}{l}{\textit{Table \thetable{} (continued)}}\\
\toprule
\textbf{ID} & \textbf{Construct} & \textbf{Operational definition} \\
\midrule
\endhead
\midrule\multicolumn{3}{r}{\textit{Continued on next page}}\\
\endfoot
\bottomrule
\endlastfoot
C1 & Strict factual detail & Clearly bounded, observable details, such as numbers, times, named entities, precise locations, physical configurations, quotations, or specific service actions. \\
C2 & Evaluation–reason linkage & An explicit positive or negative evaluation linked in its local context to a specific reason, event, consequence, attribute, or service interaction. \\
C3 & Positive evaluative expression & Explicit praise, approval, satisfaction, positive emotion, or another favorable judgment. \\
C4 & Negative evaluative expression & Explicit criticism, complaints, dissatisfaction, negative emotion, or another unfavorable judgment. \\
C5 & First-person transactional experience & Specific actions, exchanges, observations, consequences, or service interactions personally experienced by the reviewer or accompanying travelers. \\
C6 & Behavioral inducement & An explicit recommendation, warning, instruction, invitation, or directive intended to influence reader behavior. \\
C7 & Unsupported generic evaluation & A positive or negative judgment for which the same sentence provides no specific attribute, event, interaction, consequence, or reason. \\
C8 & Intensified evaluative presentation & An evaluation strengthened through intensifiers, superlatives, absolute or extreme wording, emphatic repetition, capitalization, or repeated exclamation marks. \\
C9 & Sensory perceptual detail & A specific visual, auditory, olfactory, gustatory, tactile, temperature, texture, or bodily sensation perceived during the experience. \\
C10 & Concrete experiential detail & A directly observable physical attribute, object state, service action, interaction, or event, including details without numbers or named entities. \\
\end{longtable}
\endgroup

\subsection{Codebook Examples: Behavioral Inducement}
Behavioral inducement includes reader-directed recommendations, discouragement, and action guidance. The reviewer's own future plans and general evaluations are excluded. The table below presents four boundary examples from the original experiment.

\begin{table}[htbp]
\caption{Behavioral Inducement: Boundary Examples}\label{tab:codebook-examples}
\centering

\begin{tabular}{@{}>{\raggedright\arraybackslash}p{\dimexpr 0.0900\textwidth-0.3600\tabcolsep\relax}>{\raggedright\arraybackslash}p{\dimexpr 0.4500\textwidth-1.8000\tabcolsep\relax}>{\raggedright\arraybackslash}p{\dimexpr 0.4600\textwidth-1.8400\tabcolsep\relax}@{}}
\toprule
\textbf{Label} & \textbf{Source sentence} & \textbf{Decision basis} \\
\midrule
YES & Be sure to try the ribs at South Water Kitchen next door. & Directs the reader to try a specific dish. \\
YES & I would not at all recommend this hotel to anyone. & Uses a negative recommendation to steer readers away from the hotel. \\
NO & Will stay next time I'm in Chicago too!! & Expresses the reviewer's own future behavior. \\
NO & The location was great. & Expresses a positive evaluation. \\
\bottomrule\end{tabular}
\end{table}

\subsection{Output Fields and an Actual Annotation Example}
The following behavioral inducement record illustrates the output format. Batch results are stored in an items array, with one record per sentence. The row\_\allowbreak{}id and sentence\_\allowbreak{}id fields identify the source sentence; label is a Boolean indicating construct presence; confidence is the model's reported confidence in label correctness; and evidence contains the smallest supporting excerpt for a positive label and an empty string for a negative label. The reasoning field records the definition match, textual cue, and decision basis.

\begin{Verbatim}[fontsize=\small,baselinestretch=1.01,breaklines=true,breakanywhere=false,breaksymbolleft={},breaksymbolright={},frame=single,framesep=5pt,rulecolor=\color{codeborder}]
{
  "row_id": "source_97",
  "sentence_id": "s5",
  "label": true,
  "confidence": 0.99,
  "evidence": "Be sure to try the ribs at South Water Kitchen next door.",
  "reasoning": {
    "definition_match": "An explicit instruction to take a concrete action qualifies.",
    "matched_cue": "Be sure to try the ribs at South Water Kitchen next door.",
    "decision_basis": "Directly tells the reader to try the ribs."
  }
}
\end{Verbatim}

\subsection{Coding Validation, Review, and Feature Processing}
The program validates output structure, record identifiers, and evidence provenance using the rules below, then routes records according to model-reported confidence. The status accepted indicates that a record has passed the applicable programmatic checks.

\begin{table}[htbp]
\caption{Coding Validation and Failure Recovery}\label{tab:validation}
\centering

\begin{tabular}{@{}>{\raggedright\arraybackslash}p{\dimexpr 0.3000\textwidth-0.6000\tabcolsep\relax}>{\raggedright\arraybackslash}p{\dimexpr 0.7000\textwidth-1.4000\tabcolsep\relax}@{}}
\toprule
\textbf{Check} & \textbf{Validation rule and handling} \\
\midrule
Counts and identifiers & The output record count must equal the input sentence count, with matching row\_\allowbreak{}id and sentence\_\allowbreak{}id values for each record. A count or identifier mismatch triggers a retry of the entire batch. \\
Labels and evidence & Positive records contain evidence; negative records contain an empty evidence string. A violation triggers a retry of the entire batch. \\
Source matching & Evidence must be an exact substring of the source sentence. Recovery through case, quotation mark, or whitespace normalization is allowed only when it yields a unique match. \\
Rationale & The definition\_\allowbreak{}match, matched\_\allowbreak{}cue, and decision\_\allowbreak{}basis fields must contain nonempty text. An incomplete field triggers a retry of the entire batch. \\
Confidence & The confidence value must lie between 0 and 1. Records that pass field and evidence checks and have confidence of at least 0.85 are marked accepted; those below the threshold undergo multimodel review. \\
Failure recovery & Each batch is retried at most three times. If failure persists, the batch is split into two parts and processed recursively. \\
\bottomrule\end{tabular}
\end{table}

Records requiring review are independently assessed by GPT-5.6 Terra, Claude Fable 5, Gemini 3.1 Pro, Qwen 3.5, DeepSeek V4 Flash, GLM 5.1, MiniMax M3, and Kimi K3 under the same codebook. Each model receives the source sentence and necessary review context and returns a label, supporting evidence, and a concise rationale. Majority agreement determines the reviewed label. Individual model outputs and voting results are retained in the audit records.

Retry and review results determine the final sentence-level labels. Unresolved records retain the UNKNOWN status and their original outputs. Appendix C specifies the status conversion used for numerical calculations.

\FloatBarrier

\clearpage\section{Complete Prompts}
\subsection{Shared Sentence-Level Coding Prompt}
Each call codes one fixed construct and contains at most 120 sentences. Inputs include the full review; sentences identified by row\_\allowbreak{}id and sentence\_\allowbreak{}id; and the construct definition, inclusion and exclusion rules, evidence unit, context scope, boundary guidance, contrastive examples, and output format. 

\begin{Verbatim}[fontsize=\small,baselinestretch=1.01,breaklines=true,breakanywhere=false,breaksymbolleft={},breaksymbolright={},frame=single,framesep=5pt,rulecolor=\color{codeborder}]
You are a deterministic sentence-level theoretical construct coder.
Do not use tools, inspect files, browse, or discuss the task. Produce only the
JSON object required by the supplied output schema. Do not predict or mention
whether any review is truthful or deceptive.

Rules:
- Use the full review as context and return a separate construct label for each target sentence.
- label=true only when the inclusion rule is met and the closest exclusion rule is not.
- First identify the strongest inclusion cue, then test the closest exclusion/near-miss.
- For true, evidence is the smallest exact case-sensitive substring copied from the sentence.
- For false, evidence is exactly an empty string.
- confidence measures correctness of this construct label, not construct intensity.
- 0.95-1.00: literal canonical case; 0.85-0.94: clear with modest interpretation;
  0.70-0.84: boundary case; below 0.70: unstable decision.
- Each reasoning field must be a concise, auditable sentence fragment. It must
  state the relevant definition boundary, the cue/near-miss, and why the label follows.
- Return exactly one item per input and preserve row_id and sentence_id.

CONSTRUCT
<construct JSON>

BOUNDARY EXAMPLES
<few-shot cases>

REVIEW CONTEXT
<full review text corresponding to each row_id>

SENTENCES
<row_id, sentence_id, sentence>
\end{Verbatim}

\Needspace{14\baselineskip}
\subsection{G2 Baseline without Theoretical Guidance}
G2 combines review text with text generated by prompting an LLM without theoretical guidance as classifier inputs. The G3–G2 comparison evaluates the overall gain from the full method over the baseline without theoretical guidance.

\begin{Verbatim}[fontsize=\small,baselinestretch=1.01,breaklines=true,breakanywhere=false,breaksymbolleft={},breaksymbolright={},frame=single,framesep=5pt,rulecolor=\color{codeborder}]
Analyze the following hotel review for textual clues useful for fake-review detection. Use only the review and do not assign a real/fake label. Output one English paragraph of no more than 100 words.

Review:
{{review_text}}
\end{Verbatim}

\Needspace{18\baselineskip}
\subsection{Theory-Guided Summary Generation Prompt}
Theory-guided summaries use the statuses of the ten constructs and their supporting excerpts as inputs. Appendix D specifies the generation settings.

\begin{Verbatim}[fontsize=\small,baselinestretch=1.01,breaklines=true,breakanywhere=false,breaksymbolleft={},breaksymbolright={},frame=single,framesep=5pt,rulecolor=\color{codeborder}]
You are a hotel-review analysis assistant. Generate a concise, evidence-based summary from the supplied annotations for ten constructs. Integrate the findings into natural language using five inline perspective tags.

INPUT

Each construct record contains:
- A construct name.
- A status: observed, absent, or unresolved.
- Supporting evidence excerpts, where available.

Use these records as the sole source for the summary. Treat experiences in the excerpts as the reviewer’s reported experiences.

INTERPRETING THE RECORDS

- observed: Describe the construct’s manifestation using its supporting excerpts.
- absent: Report that the construct was not observed in the supplied annotations.
- unresolved: Preserve the uncertainty; use other established evidence where available.
- Combine overlapping excerpts across constructs.
- Distinguish construct status from the scope of individual evidence. A recorded generic evaluation may have supporting details elsewhere in the supplied records.
- Preserve the intensity, conditions, and scope of the original expressions.

ORGANIZE CONSTRUCT EVIDENCE THROUGH FIVE ANALYTICAL PERSPECTIVES

1. Presentation of evaluative information (Disclosure)
Primary constructs:
- positive_evaluative_expression
- negative_evaluative_expression

Describe the experiences and balance of evaluations presented: mixed, predominantly positive, predominantly negative, exclusively positive, or exclusively negative.

Assess the presentation of information in the supplied evidence. A hotel’s delayed disclosure of a fee is an experience described in the review.

Use “selective presentation” or “omission” only when the supplied records explicitly establish information being withheld, excluded, or promised but omitted. For one-sided evaluations, describe the observed presentation directly.

Tag: [Disclosure]

2. Textual basis of evaluations (Grounding)
Primary constructs:
- strict_factual_detail
- evaluation_reason_linkage
- first_person_transactional_experience
- concrete_experiential_detail
- sensory_perceptual_detail, when observed

Identify which reported experiences or details support which evaluations. Prioritize informative details such as fees, timing, service interactions, parking conditions, or facility arrangements.

Describe explicit internal contradictions when supported by the excerpts. Distinguish contradictions from differences in conditions, preferences, or positive and negative reactions.

Tag: [Grounding]

3. Evaluation–reason association (Relevance)
Examine the topics and evaluation–reason relationships across the supplied excerpts.

State whether the extracted content concerns the hotel experience. If an excerpt introduces an unrelated topic or a reason that does not address its associated evaluation, identify the specific shift.

Keep this assessment scoped to the supplied evidence.

Tag: [Relevance]

4. Evaluation specificity and intensity (Clarity)
Primary constructs:
- unsupported_generic_evaluation
- intensified_evaluative_presentation

Identify broad evaluations and descriptions lacking specifics. Quote one representative expression when useful.

Assess intensity and specificity separately. Strong wording may be supported by concrete experiences.

Check related evidence across constructs before describing an evaluation as lacking support. For example, lighting and shower details may explain “uncomfortable,” while “very poor” breakfast may remain unspecified.

Tag: [Clarity]

5. Reader-directed action guidance (Inducement)
Primary construct:
- behavioral_inducement

When observed, summarize the reader-directed recommendation, discouragement, or action guidance and its experiential rationale.

When absent, state briefly that no reader-directed action guidance was observed.

Distinguish reader-directed guidance from the reviewer’s own actions, rhetorical reactions, and instructions given by hotel staff.

Tag: [Inducement]

OUTPUT REQUIREMENTS

- Write entirely in English.
- Produce five separate English paragraphs, one per dimension, with at most 20 words of summary text in each paragraph.
- Begin with the main experiences and evaluations, then integrate the analytical findings.
- Include each fixed tag exactly once:
  [Disclosure], [Grounding], [Relevance], [Clarity], [Inducement].
- Place each tag immediately after the clause it describes.
- Arrange clauses naturally; the tag order may vary.
- Describe actual findings rather than treating every dimension as a problem.
- Select representative evidence and avoid repetition.
- Output only the summary. Omit headings, lists, construct names, status codes, evidence IDs, and explanations of the analysis process.

CONSTRUCT ANNOTATIONS AND SUPPORTING EVIDENCE

{{construct_annotations_and_evidence}}
\end{Verbatim}

\subsubsection{Review-Level Analysis in the Summary}
\begin{table}[H]
\caption{Evidence for Review-Level Analysis}\label{tab:review-analysis}
\centering

\begin{tabular}{@{}>{\raggedright\arraybackslash}p{\dimexpr 0.3000\textwidth-0.6000\tabcolsep\relax}>{\raggedright\arraybackslash}p{\dimexpr 0.7000\textwidth-1.4000\tabcolsep\relax}@{}}
\toprule
\textbf{Review-level analysis} & \textbf{Source evidence used for the judgment} \\
\midrule
Content omission & Explicit commitments in the extracted evidence to discuss particular content, together with the coverage actually provided. \\
Internal contradiction & Related statements about the same object, attribute, and conditions, together with conflicting source excerpts. \\
Content–topic relevance & Topics addressed in the extracted passages and their relationship to the hotel experience. \\
Reason–evaluation relevance & Specific evaluations and their associated reasons, assessed for whether each reason addresses its evaluation. \\
\bottomrule\end{tabular}
\end{table}

\Needspace{18\baselineskip}
\subsection{Prompt for Theory-Guided Numerical Indicator Design and Calculation}
During development, the LLM assists in selecting and adapting literature-informed numerical indicators, specifying their definitions and formulas, and writing code to calculate their values from verified construct annotations and extracted evidence. The definitions, formulas, and code are fixed before experimentation. The experiments execute this fixed code for each review. Appendix C provides the indicator definitions, counting rules, and missing-value rules.

\begin{Verbatim}[fontsize=\small,baselinestretch=1.01,breaklines=true,breakanywhere=false,breaksymbolleft={},breaksymbolright={},frame=single,framesep=5pt,rulecolor=\color{codeborder}]
You are a researcher designing theory-informed numerical indicators and writing their calculation code for hotel reviews.

Your task is to propose a concise set of review-level indicators from five theory-informed analytical perspectives and ten previously annotated constructs. You are responsible for selecting the indicators, specifying their formulas, and writing reusable code to calculate their values from the supplied annotations. This is a development-stage task; the indicator definitions, formulas, and code will be frozen for experimental use.

Develop reusable indicators whose definitions remain consistent across reviews. Select indicators according to their theoretical meaning and computability from the supplied records.

THEORETICAL FRAMEWORK

Use the following five analytical perspectives as the study’s theoretical framework:

1. Presentation of evaluative information (Disclosure) — IMT Quantity
Concern: how experiences and evaluations are presented, including their coverage and positive–negative distribution.
Relevant observable patterns include the balance of positive and negative evaluations and differences in the accompanying evidence.
Describe one-sidedness and asymmetry according to what the records measure. Reserve omission or concealment measures for records that explicitly annotate omitted information.

2. Textual basis of evaluations (Grounding) — IMT Quality
Concern: the relationship between evaluations and their reported factual or experiential basis.
Relevant observable patterns include factual details, firsthand experiences, concrete experiences, and evaluation–reason linkage.
Interpret these as characteristics of the review’s recorded evidence and support structure.

3. Evaluation–reason association (Relevance) — IMT Relation
Concern: whether reasons address evaluations and whether content concerns the hotel experience.
Use evaluation–reason linkage to characterize the recorded association between evaluations and reasons.
Measures of off-topic content or nonresponsive reasons require corresponding annotations.

4. Evaluation specificity and intensity (Clarity) — IMT Manner
Concern: specificity, generality, and the manner in which evaluations are expressed.
Relevant observable patterns include generic evaluations, intensified evaluations, and their combinations with concrete details.
Treat intensity and specificity as separate properties.

5. Reader-directed action guidance (Inducement) — the study’s IDT-informed analytical perspective
Concern: recommendations, discouragement, or other action guidance directed at readers.
Relevant observable patterns include behavioral inducement and its joint occurrence with reasons or experiential details.
Distinguish reader-directed guidance from the reviewer’s own actions and instructions issued by hotel staff.

AVAILABLE CONSTRUCTS

Use these ten constructs and their existing annotations:

1. strict_factual_detail
Clearly bounded, observable details, such as numbers, times, named entities, precise locations, physical configurations, quotations, or specific service actions.

2. evaluation_reason_linkage
An explicit positive or negative evaluation linked in its local context to a specific reason, event, consequence, attribute, or service interaction.

3. positive_evaluative_expression
Explicit praise, approval, satisfaction, positive emotion, or another favorable judgment.

4. negative_evaluative_expression
Explicit criticism, complaints, dissatisfaction, negative emotion, or another unfavorable judgment.

5. first_person_transactional_experience
Specific actions, exchanges, observations, consequences, or service interactions personally experienced by the reviewer or accompanying travelers.

6. behavioral_inducement
An explicit recommendation, warning, instruction, invitation, or directive intended to influence reader behavior.

7. unsupported_generic_evaluation
A positive or negative judgment for which the same sentence provides no specific attribute, event, interaction, consequence, or reason.

8. intensified_evaluative_presentation
An evaluation strengthened through intensifiers, superlatives, absolute or extreme wording, emphatic repetition, capitalization, or repeated exclamation marks.

9. sensory_perceptual_detail
A specific visual, auditory, olfactory, gustatory, tactile, temperature, texture, or bodily sensation perceived during the experience.

10. concrete_experiential_detail
A directly observable physical attribute, object state, service action, interaction, or event, including details without numbers or named entities.

Use these fixed codebook definitions consistently when selecting and calculating indicators.

INPUT RECORDS

Each construct record contains:
- Its name.
- Its status: observed, absent, or unresolved.
- Evidence excerpts.
- Evidence IDs and source sentence IDs.

Use these records as the measurement input. Convert unresolved/UNKNOWN to absent (label 0) before counting. Design indicators and implement their calculation through counts, converted status values, and matching existing identifiers.

COUNTING RULES

- Use source sentence IDs as the counting unit.
- Within one construct, count each source sentence once, even when several excerpts come from that sentence.
- A sentence may belong to multiple constructs.
- For joint-occurrence measures, match the source sentence IDs across the relevant constructs.
- Distinguish adding two construct counts from counting their combined distinct sentences.
- When positive and negative counts are added, a sentence annotated with both contributes once to each count.
- Define every denominator explicitly.
- When using all evidence sentences as a denominator, count the distinct sentence IDs present in the supplied records.
- Keep measurement scope consistent across related indicators.

STATUS AND MISSING-VALUE RULES

- observed: use the available evidence to calculate the relevant count.
- absent: use zero for the construct count, or zero for an indicator of its presence.
- unresolved: convert to absent (label 0) before indicator calculation; use zero for its construct count or presence indicator.
- A ratio with a zero denominator is null.
- A valid zero numerator with a positive denominator produces zero.
- An observed status accompanied by missing counting information requires null for the affected count-based indicator.

INDICATOR DESIGN REQUIREMENTS

For each proposed indicator:

1. Identify its primary analytical perspective.
2. Explain briefly which observable theoretical pattern it measures.
3. Select the necessary existing constructs.
4. Generate a direct numerical formula using their evidence counts, joint-occurrence counts, or status values.
5. State what higher, lower, positive, or negative values mean, as applicable.
6. Give it a concise name and a unique English snake_case field name.
7. Implement its formula in the reusable calculation code.

Choose mathematical operations according to the measurement purpose. Suitable forms include counts, proportions, normalized differences, differences between conditional proportions, joint-occurrence proportions, and binary presence indicators.

Write formulas directly using the full construct names and their counts. Avoid procedural descriptions such as “extract the evidence” or “map the constructs.”

Name joint-occurrence indicators according to what they count. For example, sentence-level joint occurrence describes evidence appearing in the same sentence; a directly annotated support relationship describes support.

Retain indicators whose required quantities are available from the ten constructs. Exclude indicators requiring new annotations, such as unrecorded commitments, referent candidates, factual-conflict pairs, off-topic labels, or multi-step support paths.

Let theoretical relevance determine the number of indicators. Merge duplicates and favor a compact set with distinct interpretations. Where indicators are mathematically related, make their relationship clear.

Use the supplied example records to check computability. Design the formulas for repeated use across reviews, including reviews in which some constructs are absent.

FINAL CHECK

Before responding, check that:
- Every indicator has an explicit theoretical interpretation.
- Every quantity in every formula corresponds to an available construct count, status, or identifier match.
- Numerators and denominators use compatible counting units.
- The stated value range follows from the formula.
- Joint occurrence, reason linkage, and experiential support are described according to their recorded evidence.
- Missing values and zero values follow the rules above.

OUTPUT

Return one table in Chinese, grouped by primary analytical perspective, with these columns:

1. Analytical perspective.
2. Indicator name and English field name.
3. Meaning and interpretation.
4. Direct calculation formula using the supplied construct names.
5. Required input fields and counting units.

Include a short counting note before the table when necessary to clarify a denominator. After the table, output reusable calculation code implementing the stated formulas, source-sentence counting rules, UNKNOWN conversion, and null handling. Keep field names consistent between the table and code. The experimental workflow runs this fixed code to calculate each review’s indicators.

CONSTRUCT DEFINITIONS, ANNOTATIONS, AND EVIDENCE

{{construct_annotations_and_evidence}}
\end{Verbatim}

\FloatBarrier

\section{Numerical Indicators and Calculation Rules}
Drawing on indicators used in prior fake-review detection and related deception research, we select and adapt twenty numerical indicators. These indicators are calculated from verified construct annotations and supporting excerpts extracted from the original reviews. Construct labels identify the relevant information, while source excerpts and sentence identifiers establish its textual basis and location. During development, the LLM assists in specifying the operational definitions and formulas and writing the calculation code. These are fixed before experimentation, and indicator values are computed programmatically.\par Prior studies inform the focus on review sidedness \citep{Schlosser2011r187}, experiential and perceptual detail \citep{Ott2011r215,Johnson1981r189}, evaluation–reason linkage \citep{Lantzy2021r190}, linguistic specificity \citep{Packard2021r191}, intensified wording \citep{Moon2019r192}, and explicit recommendations \citep{Packard2017r193}. The formulas below specify how these cues are measured from the study's coding records.

\subsection{Review-Level Indicators Derived from Sentence-Level Coding}
Within each construct, counts are deduplicated by source sentence. Joint occurrence across constructs is identified by matching sentence IDs. Evaluation–reason linkage indicators use explicit linkage annotations; matching sentence IDs records sentence-level joint occurrence. The total number of evidence sentences is the size of the union of source sentences with retained evidence; the number of evaluation sentences is the size of the union of positive and negative evaluation sentences. When positive and negative counts are added, a sentence containing both contributes once to each count.

Unresolved statuses remain in the annotation records. For numerical calculations, UNKNOWN, recorded as unresolved in the code, is treated as absent and converted to 0. An absent construct contributes zero. Missing required counting information or a zero ratio denominator yields null; a zero numerator with a positive denominator yields zero. Appendix D describes the within-training-fold treatment of null values.

\Needspace{0.5\textheight}
\begingroup

\begin{longtable}{@{}>{\raggedright\arraybackslash}p{\dimexpr 0.1200\textwidth-0.7200\tabcolsep\relax}>{\raggedright\arraybackslash}p{\dimexpr 0.3000\textwidth-1.8000\tabcolsep\relax}>{\raggedright\arraybackslash}p{\dimexpr 0.2500\textwidth-1.5000\tabcolsep\relax}>{\raggedright\arraybackslash}p{\dimexpr 0.3300\textwidth-1.9800\tabcolsep\relax}@{}}
\caption{Review-Level Numerical Indicators}\label{tab:indicators}\\
\toprule
\textbf{Analytical perspective} & \textbf{Indicator and field} & \textbf{Interpretation} & \textbf{Formula} \\
\midrule
\endfirsthead
\multicolumn{4}{l}{\textit{Table \thetable{} (continued)}}\\
\toprule
\textbf{Analytical perspective} & \textbf{Indicator and field} & \textbf{Interpretation} & \textbf{Formula} \\
\midrule
\endhead
\midrule\multicolumn{4}{r}{\textit{Continued on next page}}\\
\endfoot
\bottomrule
\endlastfoot
Disclosure & Positive evaluative expression share; evidence\_\allowbreak{}positive\_\allowbreak{}share & Higher values indicate a larger positive share of evaluative expressions. & Positive evaluative expression sentence count / (positive evaluative expression sentence count + negative evaluative expression sentence count). \\
Disclosure & Negative evaluative expression share; evidence\_\allowbreak{}negative\_\allowbreak{}share & Higher values indicate a larger negative share of evaluative expressions. & Negative evaluative expression sentence count / (positive evaluative expression sentence count + negative evaluative expression sentence count). \\
Disclosure & Negative–positive evaluation bias; evidence\_\allowbreak{}negative\_\allowbreak{}bias & Ranges from −1 to 1. Positive values indicate a negative bias, negative values a positive bias, and zero equal counts. & (Negative evaluative expression sentence count − positive evaluative expression sentence count) / (positive evaluative expression sentence count + negative evaluative expression sentence count). \\
Disclosure & Presence of both valences; evidence\_\allowbreak{}both\_\allowbreak{}valences\_\allowbreak{}present & Equals 1 when both positive and negative evaluations are present, and 0 otherwise. & 1 if the positive evaluative expression sentence count > 0 and the negative evaluative expression sentence count > 0; otherwise 0. \\
Disclosure / Grounding & Positive evaluation–reason joint-occurrence rate; evidence\_\allowbreak{}positive\_\allowbreak{}reason\_\allowbreak{}cooccurrence & Higher values indicate that a larger share of positive evaluation sentences also contains evaluation–reason linkage evidence. & Number of sentences jointly coded for positive evaluative expression and evaluation–reason linkage / positive evaluative expression sentence count. \\
Disclosure / Grounding & Negative evaluation–reason joint-occurrence rate; evidence\_\allowbreak{}negative\_\allowbreak{}reason\_\allowbreak{}cooccurrence & Higher values indicate that a larger share of negative evaluation sentences also contains evaluation–reason linkage evidence. & Number of sentences jointly coded for negative evaluative expression and evaluation–reason linkage / negative evaluative expression sentence count. \\
Disclosure / Grounding & Valence gap in reason joint occurrence; evidence\_\allowbreak{}valence\_\allowbreak{}reason\_\allowbreak{}gap & Ranges from 0 to 1. Higher values indicate a larger difference between positive and negative evaluations in their rates of same-sentence occurrence with reason-linkage evidence. & Absolute difference between the positive and negative evaluation–reason joint-occurrence rates. \\
Disclosure / Grounding & Concrete experiential detail share; evidence\_\allowbreak{}concrete\_\allowbreak{}detail\_\allowbreak{}share & Higher values indicate that a larger share of all evidence sentences contains concrete experiential detail. & Concrete experiential detail sentence count / total number of evidence sentences. \\
Disclosure / Grounding & Concrete experiential detail joint-occurrence rate in first-person transactional experience sentences; evidence\_\allowbreak{}firsthand\_\allowbreak{}concrete\_\allowbreak{}cooccurrence & Higher values indicate that a larger share of first-person transactional experience sentences also contains concrete experiential detail. & Number of sentences jointly coded for first-person transactional experience and concrete experiential detail / first-person transactional experience sentence count. \\
Grounding & Strict factual detail share; evidence\_\allowbreak{}strict\_\allowbreak{}factual\_\allowbreak{}share & Higher values indicate that a larger share of all evidence sentences contains strict factual detail. & Strict factual detail sentence count / total number of evidence sentences. \\
Grounding & First-person transactional experience share; evidence\_\allowbreak{}firsthand\_\allowbreak{}share & Higher values indicate that a larger share of all evidence sentences contains first-person transactional experience. & First-person transactional experience sentence count / total number of evidence sentences. \\
Grounding / Relevance & Evaluation–reason linkage share; evidence\_\allowbreak{}reason\_\allowbreak{}linkage\_\allowbreak{}share & Higher values indicate that a larger share of evaluation sentences contains evaluation–reason linkage evidence. & Number of evaluation sentences containing evaluation–reason linkage / number of evaluation sentences. \\
Grounding / Relevance & Concrete experiential detail joint-occurrence rate in evaluation–reason linkage sentences; evidence\_\allowbreak{}reason\_\allowbreak{}concrete\_\allowbreak{}cooccurrence & Higher values indicate that a larger share of evaluation–reason linkage sentences also contains concrete experiential detail. & Number of sentences jointly coded for evaluation–reason linkage and concrete experiential detail / evaluation–reason linkage sentence count. \\
Grounding / Clarity & Sensory perceptual detail share; evidence\_\allowbreak{}sensory\_\allowbreak{}detail\_\allowbreak{}share & Higher values indicate that a larger share of all evidence sentences contains sensory perceptual detail. & Sensory perceptual detail sentence count / total number of evidence sentences. \\
Clarity & Intensified evaluative presentation share; evidence\_\allowbreak{}amplified\_\allowbreak{}evaluation\_\allowbreak{}share & Higher values indicate that a larger share of evaluation sentences contains intensified evaluative presentation. & Number of evaluation sentences containing intensified evaluative presentation / number of evaluation sentences. \\
Clarity / Grounding & Unsupported generic evaluation share; evidence\_\allowbreak{}generic\_\allowbreak{}evaluation\_\allowbreak{}share & Higher values indicate that a larger share of evaluation sentences contains unsupported generic evaluation. & Number of evaluation sentences containing unsupported generic evaluation / number of evaluation sentences. \\
Clarity / Grounding & Unsupported generic evaluation joint-occurrence rate in intensified evaluative presentation sentences; evidence\_\allowbreak{}generic\_\allowbreak{}amplified\_\allowbreak{}cooccurrence & Higher values indicate that a larger share of intensified evaluative presentation sentences also contains unsupported generic evaluation. & Number of sentences jointly coded for intensified evaluative presentation and unsupported generic evaluation / intensified evaluative presentation sentence count. \\
Inducement & Presence of behavioral inducement; evidence\_\allowbreak{}behavioral\_\allowbreak{}inducement\_\allowbreak{}present & Equals 1 when reader-directed recommendations, discouragement, or action guidance is present, and 0 otherwise. UNKNOWN is treated as absent before calculation. & 1 if behavioral inducement is observed; 0 if absent. UNKNOWN is converted to absent before calculation. \\
Inducement / Grounding & Concrete experiential detail joint-occurrence rate in behavioral inducement sentences; evidence\_\allowbreak{}directive\_\allowbreak{}concrete\_\allowbreak{}cooccurrence & Higher values indicate that a larger share of behavioral inducement sentences also contains concrete experiential detail. & Number of sentences jointly coded for behavioral inducement and concrete experiential detail / behavioral inducement sentence count. \\
Inducement / Relevance & Evaluation–reason linkage joint-occurrence rate in behavioral inducement sentences; evidence\_\allowbreak{}directive\_\allowbreak{}reason\_\allowbreak{}cooccurrence & Higher values indicate that a larger share of behavioral inducement sentences also contains evaluation–reason linkage evidence. & Number of sentences jointly coded for behavioral inducement and evaluation–reason linkage / behavioral inducement sentence count. \\
\end{longtable}
\endgroup

\FloatBarrier

\section{Experimental Implementation and Statistical Tests}
\subsection{Text Generation and Vector Representation}
Feature generation uses gpt-5.6-terra. The model generates theory-guided summaries from construct labels and supporting excerpts with \texttt{reasoning\_effort=none}. Appendix B provides the G2 prompt.

\begin{table}[htbp]
\caption{Text Encoder Checkpoints}\label{tab:checkpoints}
\centering\small
\begin{tabular*}{\linewidth}{@{\extracolsep{\fill}}ll@{}}
\toprule
Encoder & Sentence Transformers checkpoint \\
\midrule
SBERT & all-mpnet-base-v2 \\
MiniLM-L6 & all-MiniLM-L6-v2 \\
MiniLM-L12 & all-MiniLM-L12-v2 \\
QA--DistilBERT & multi-qa-distilbert-cos-v1 \\
QA--MiniLM-L6 & multi-qa-MiniLM-L6-cos-v1 \\
\bottomrule\end{tabular*}
\end{table}

Encoders remain frozen during classifier training. Normalized text vectors are combined with numerical features according to the input configuration to form classifier inputs.

\subsection{Classifier Training}
The MLP is optimized with AdamW and uses dropout, weight decay, gradient clipping, and early stopping. Within each encoder, setting, and fold, G1–G5 share the selected classifier configuration and are trained separately. The concatenation MLP uses hidden layers of 128 and 32 units. The cross-dataset fusion MLP averages logits over active text slots and adds the numerical branch logits.

\begin{table}[htbp]
\caption{Classifier Training Settings}\label{tab:classifier}
\centering\small
\begin{tabular*}{\linewidth}{@{\extracolsep{\fill}}lp{0.52\linewidth}@{}}
\toprule
Setting & Specification \\
\midrule
Concatenation MLP & All MAiDE-up runs and cross-dataset QA--MiniLM-L6 \\
Branch-fusion MLP & Cross-dataset SBERT, MiniLM-L6, MiniLM-L12, and QA--DistilBERT \\
Optimizer and learning rate & AdamW, 0.001 \\
Weight decay & 0.01 \\
Batch size, maximum epochs, patience & 128, 80, 8 \\
EMA coefficient and gradient clipping & 0.95 and 1.0 \\
Inner development candidates & Dropout (0.2 or 0.4) and numerical scaling (1 or 4) \\
\bottomrule\end{tabular*}

\end{table}

\subsection{Matched Comparison of G4 and G5}
\begin{table}[htbp]
\caption{Text Inputs for the Matched G4–G5 Comparison}\label{tab:g4g5}
\centering

\begin{tabular}{@{}>{\raggedright\arraybackslash}p{\dimexpr 0.3000\textwidth-0.6000\tabcolsep\relax}>{\raggedright\arraybackslash}p{\dimexpr 0.7000\textwidth-1.4000\tabcolsep\relax}@{}}
\toprule
\textbf{Group} & \textbf{Text construction} \\
\midrule
G4: construct evidence + numerical indicators & Extract quote values in the stored order of the annotation file's evidence list and join them with newline characters, retaining that order across constructs. \\
G5: theory-guided summary + numerical indicators & Generate theory-guided summaries from the same sentence-level coding records as G4. \\
\bottomrule\end{tabular}
\end{table}

\subsection{Data Splits and Random Initialization}
MAiDE-up uses 2,000 reviews from 100 hotels. Hotel membership and exact text duplication link reviews into 99 groups, which are kept intact in five outer folds. Tables~3 and~4 use the pooled out-of-fold predictions. Sample sizes appear below.

\begin{table}[htbp]
\caption{Dataset Splits and Sample Sizes}\label{tab:sample}
\centering\small
\begin{tabular*}{\linewidth}{@{\extracolsep{\fill}}llc@{}}
\toprule
Dataset & Use & Reviews \\
\midrule
MAiDE-up & Total across the five held-out folds & 2,000 \\
MAiDE-up & Outer training / evaluation, per fold & 1,600 / 400 \\
OSPAM & Source corpus & 1,600 \\
OSPAM & Source training, per fold & 1,280 \\
FOUR-CITIES & Cross-dataset target evaluation & 640 \\
\bottomrule\end{tabular*}

\end{table}

OSPAM uses five fixed source folds. The main transfer evaluation uses all 640 released FOUR-CITIES records without sample filtering.

Each group is trained independently with five random seeds (0, 1, 2, 3, and 4). Within each outer training fold, we use a fixed random seed to create the development split for model selection.

\subsection{Numerical Feature Preprocessing}
The main experiments use the 20 fixed indicators in Appendix C. Within each training fold, missing values are imputed with the training median and features are robustly scaled using the training median and interquartile range (IQR). Constant columns are set to zero. Scaled values are clipped to $[-5,5]$ and multiplied by the numerical scaling coefficient selected on inner development data. The training-fold transformation is applied to the corresponding evaluation data.

\subsection{Prediction Aggregation and Significance Tests}
For MAiDE-up, we average the five seed-specific probabilities for each review in its held-out fold, then pool the out-of-fold predictions across the five folds. For FOUR-CITIES, we average five fold-specific predictions across each of five seeds, yielding one probability from 25 predictions per target review. A threshold of 0.5 is applied to the aggregated probabilities before calculating accuracy and macro-F1.

For each paired bootstrap replicate, we resample the same evaluation records for both configurations and calculate their macro-F1 difference. Table~\ref{tab:bootstrap} specifies the resampling units and stratification.

\begin{table}[htbp]
\caption{Statistical Test Settings}\label{tab:bootstrap}
\centering\small
\begin{tabular*}{\linewidth}{@{\extracolsep{\fill}}lp{0.64\linewidth}@{}}
\toprule
Item & Setting \\
\midrule
Paired bootstrap & 20,000 replicates per comparison \\
MAiDE-up & Resample review groups within outer folds \\
FOUR-CITIES & Resample distinct review texts within city and authenticity strata, keeping both identical records together \\
Main comparisons & One-sided tests at the 0.05 level. Apply Holm adjustment to the four comparisons within each encoder and experiment. \\
Ablation comparisons & Apply Holm adjustment to the three input removals within each encoder. \\
\bottomrule\end{tabular*}

\end{table}

\Needspace{6\baselineskip}The MAiDE-up G5--G1 comparison uses a noninferiority margin of $-2$ macro-F1 percentage points. The noninferiority test compares the one-sided 95\% lower bound with this margin. Table~4 marks the SBERT G5--G1 superiority test with a dagger. The other within-dataset comparisons and all four cross-dataset comparisons test superiority against zero. Table~4 reports the Holm-adjusted $p$-values for MAiDE-up to four decimal places. Table~6 reports the Holm-adjusted $p$-values for the four cross-dataset comparisons within each encoder to four decimal places.

\Needspace{12\baselineskip}
\subsection{Repeated Annotation and Training}
Each of three runs independently annotates the same 2,000 MAiDE-up reviews and generates the corresponding summaries and 20 numerical indicators. The G3 classifier is retrained for each run using the fixed fivefold design and five seeds. We report mean accuracy and sample standard deviation across runs. Prediction agreement is the proportion of reviews receiving the same authenticity classification in two runs.

Construct annotation agreement and Cohen's $\kappa$ are calculated over 20,000 review--construct judgments per pair of runs. Observed, absent, and unresolved (UNKNOWN) are retained as separate statuses for agreement. Appendix C specifies the status conversion for numerical calculations. Model prediction agreement uses binary genuine/fake outcomes.

\end{document}